\documentclass{article}
\pdfoutput=1
\usepackage[margin=1in]{geometry}
\usepackage[T1]{fontenc}
\usepackage{microtype}
\usepackage{graphicx}
\usepackage{subcaption}
\usepackage[table]{xcolor}
\definecolor{rowhi}{HTML}{EEF6F3}
\usepackage{amsmath}
\usepackage{amsthm}  % Theorem environment support
\usepackage{booktabs}
\usepackage{enumitem}
\usepackage{placeins}
\usepackage{xurl}
\usepackage[hidelinks]{hyperref}

\newtheorem{proposition}{Proposition}

\title{FasterOmni: Training-Free Codec-Aware and Pipeline-Accelerated Inference for Omnimodal Video Reasoning}
\author{
  Haodong Zhang \qquad Rui Xu\thanks{Corresponding author.} \\
  College of Information Science and Technology, Jinan University, Guangzhou, China \\
  \texttt{zhang1010761880@stu2022.jnu.edu.cn}, \texttt{ruixu@jnu.edu.cn}
}
\date{}

\begin{document}

\maketitle

% ===================================================================
% Abstract for FasterOmni
% ===================================================================

\begin{abstract}
Deploying 7B--9B omnimodal large language models on single-GPU workstations and local edge servers (24--32\,GB GPU memory) remains costly in both latency and memory, even on 30--180\,s clips. Standard 32-frame inference on Qwen2.5-Omni-7B produces $\sim$11,520 visual tokens alongside audio, pushing reserved GPU memory to 30.05\,GiB and spending 59.9\% of wall-clock time outside GPU generation on host video decoding and preparation. Existing training-free accelerators target only half of this pipeline: in-LLM token pruners still decode and encode all 32 frames per query ($1.05\times$--$1.08\times$ end-to-end speedup), whereas per-query semantic frame selectors add multi-second auxiliary scoring overhead ($0.62\times$) and block cross-query reuse in multi-turn video QA.

We present \textbf{FasterOmni}, a training-free, codec-aware acceleration system that removes upstream decoding, encoding, and pipeline bottlenecks directly in the compressed Group-of-Pictures (GOP) domain. First, a \textit{dual-threshold I-frame supply gate} ($N_{\min}{=}4, N_{\text{floor}}{=}24$) inspects keyframe counts before pixel decoding: it falls back to pixel-domain P/B-frame sampling on keyframe-scarce short clips, and keeps extra self-contained I-frames up to a retention floor on sparsely encoded web videos. Second, FasterOmni uses query-agnostic uniform I-frame sampling, which we prove achieves minimax-optimal temporal coverage without accessing the question. Third, FasterOmni combines gated seek-first decoding and KL-calibrated visual token withdrawal (layer-19 \texttt{VTW19} on Qwen, which also compresses fallback inputs) with prepared-input reuse, asynchronous CPU prefetch (\texttt{PrefetchRingBuffer}), and cross-query caching of visual and audio features (\texttt{EncoderCache}).

On 1,322 questions from 766 videos across Video-MME, NExT-QA, and MVBench, the complete pipeline (\textbf{FasterOmni-Full}) delivers \textbf{3.32$\times$ end-to-end speedup} over 32-frame Qwen ($5.64\times$ on follow-up queries at $1.01$\,s/query), while its per-query ablation without reuse, prefetch, or caching (\textbf{FasterOmni-Core}) still reaches $1.52\times$. Full accelerates GPU execution by $1.95\times$ and cuts peak reserved memory by 18.2\% ($30.05$ to $24.58$\,GiB). On 1,190 audio-bearing queries, Full reaches $3.61\times$ speedup versus OmniZip's $1.08\times$. Core and Full produce identical outputs on all 1,322 questions, retaining $76.85\%$ accuracy ($-1.36$\,pp vs.\ Qwen's $78.21\%$; exact McNemar and video-cluster sign-flip tests, both $p{=}0.063$).
Transferring the same gate ($N_{\min}{=}4, N_{\text{floor}}{=}24$) zero-shot to MiniCPM-o~4.5 (9B) with 25-question KL-calibrated layer-22 withdrawal (\texttt{VTW22}) yields \textbf{2.16$\times$ end-to-end speedup} ($2.70\times$ on Video-MME, $2.95\times$ on follow-up queries) across all 1,322 questions at $77.00\%$ versus $77.76\%$ accuracy ($p{=}0.295$) with exact Core--Full parity.
Code and reproduction artifacts are available at \url{https://github.com/holEeast979/FasterOmni}.
\end{abstract}

% ===================================================================
% Introduction Section for FasterOmni
% ===================================================================

\section{Introduction}
\label{sec:introduction}

Recent video-language and omnimodal models handle multimodal tasks ranging from video question answering and causal event understanding to audio-visual perception~\cite{qwen2.5-omni,minicpmo45,videollama2,llava-next-video}. Practical video reasoning workloads fall into two main regimes. The first is long-form archival analysis, where an upstream retrieval stage localizes candidate segments from multi-hour streams~\cite{ava2026}. The second is interactive or multi-turn question answering over short-to-medium clips (up to 180\,s), which underpins educational clip review, local media search, content moderation, and standard video QA benchmarks where users often ask follow-up questions on the same clip. Unlike cloud multi-GPU clusters tuned for batch throughput, privacy-sensitive local deployments must keep per-query latency low on a single 24--32\,GB workstation GPU~\cite{powerinfer,flexgen}. Even on 30--180\,s clips, standard 32-frame inference on a 7B omnimodal backbone generates $\sim$11,520 visual tokens alongside audio, pushing reserved GPU memory to 30.05\,GiB (22.18\,GiB allocated) and end-to-end latency past $5$\,s per query. Of that wall-clock time, 59.9\% is spent outside GPU generation on host video decoding and preparation, and this work repeats on every follow-up question.

Conventional acceleration methods focus on model-side compression such as quantization~\cite{smoothquant}, knowledge distillation~\cite{tinybert}, and weight pruning~\cite{llama-pruning}. These techniques shrink parameter footprint, yet leave \textbf{input-side redundancy} untouched. Video QA selects a small frame subset from hundreds or thousands of source frames, but standard pipelines still decode streams sequentially in the pixel domain and re-encode media features on every query.

Recent work has studied input-level frame selection and token compression~\cite{vllm_accel_survey}. Question-conditioned selectors such as AKS~\cite{aks2025} and FOCUS~\cite{focus2025} score candidate frames against each prompt with an auxiliary vision-language model to balance relevance and coverage. Per-query neural scoring, however, adds multi-second latency: in our end-to-end evaluation (Section~\ref{sec:experiments}), FOCUS ran at $0.62\times$ the speed of the unoptimized baseline. Tying frame selection to the prompt also prevents reusing encoded media features across follow-up turns. Conversely, training-free token compressors inside the LLM or vision encoder~\cite{fastv,holitom,earlytom,omnizip,omnifit,omniscope} leave host pixel decoding untouched. In-LLM pruners such as FastV~\cite{fastv} and OmniZip~\cite{omnizip} still decode and encode all 32 frames per query ($1.05\times$--$1.08\times$ end-to-end speedup), and one-way audio-guided visual pruning can drop key visual cues that occur without matching audio~\cite{omniscope,omnifit}. In short, per-query semantic selection is too slow and blocks multi-turn reuse, whereas inner-model pruning leaves host decoding and repeated feature encoding on the critical path.

\textbf{We address both bottlenecks by moving frame selection into the compressed bitstream.} Video codecs partition streams into Groups of Pictures (GOPs), each starting with a self-contained I-frame that decodes independently without referencing neighboring frames. Unlike P/B-frames that store motion-compensated residuals, I-frames hold complete images and support direct random access. Moreover, \textbf{I-frame positions can be read from container packet headers before decoding any pixels}, allowing millisecond-level frame selection at the input stage.

We present \textbf{FasterOmni}, a codec-aware video reasoning acceleration system that exploits GOP structure for input-side optimization while preserving answer quality. FasterOmni addresses three key challenges:

\begin{enumerate}[leftmargin=*,nosep]
    \item \textbf{Heterogeneous I-frame supply.} Keyframe density spans three regimes across real video collections: 65.6\% of MVBench~\cite{mvbench} clips contain at most two I-frames, NExT-QA~\cite{nextqa} averages 52.0 I-frames per video ($\sim$1.0\,s GOPs), and web-encoded Video-MME~\cite{videomme} clips have a sparser median of 24 I-frames ($\sim$3.4\,s GOPs). Fixed-ratio I-frame subsampling causes sharp accuracy loss on keyframe-scarce clips (50.84\% vs.\ 67.23\% on MVBench) and under-samples fine-grained details when sparse web GOPs are halved to 12 frames. FasterOmni introduces a \textit{dual-threshold I-frame supply gate} ($N_{\min}{=}4, N_{\text{floor}}{=}24$) that falls back to pixel-domain sampling on ultra-sparse clips and keeps extra available I-frames up to a retention floor on moderately sparse videos without decoding P/B-frames.

    \item \textbf{Temporal coverage without question access.} Unlike question-aware methods like FOCUS, FasterOmni selects frames before the question arrives, enabling cross-query reuse. Without semantic guidance, we show that uniform placement minimizes worst-case continuous temporal gaps at $T/(K-1)$ (Proposition~\ref{prop:minimax_gap}) and establish exact discrete coverage bounds for GOP-index-uniform keyframe sampling.

    \item \textbf{End-to-end system bottlenecks beyond frame selection.} Cutting frame counts alone still leaves a median of 5,040 visual tokens (mean 5,661) per gated query on Qwen, leaves fallback queries uncompressed inside the LLM, and repeats host decoding and ViT/Whisper encoding across follow-up queries on the same clip. FasterOmni pairs seek-first I-frame decoding, cross-query encoder caching, and process-isolated asynchronous CPU prefetch with KL-calibrated visual token withdrawal (VTW~\cite{vtw}) into an end-to-end, retraining-free pipeline.
\end{enumerate}

Our contributions are:

\begin{itemize}[leftmargin=*,nosep]
    \item A codec-aware frame selection method with dual-threshold supply gating ($N_{\min}, N_{\text{floor}}$) that adapts across scarce, moderate, and dense GOP regimes. It prevents accuracy collapse on low-keyframe clips and preserves fine-grained perception on sparsely encoded web videos without P/B-frame decoding.

    \item A formal temporal coverage guarantee for query-agnostic frame selection (Section~\ref{subsec:frame_selection}), showing that uniform I-frame placement is minimax-optimal under worst-case assumptions and empirically competitive with codec-derived weighting heuristics.

    \item An end-to-end acceleration runtime combining seek-first I-frame decoding, cross-query encoder caching, and process-isolated asynchronous CPU prefetch with KL-calibrated VTW~\cite{vtw} for downstream and fallback compression without retraining. Across \textbf{1,322 questions on 766 unique videos} on Qwen2.5-Omni-7B, FasterOmni-Full delivers \textbf{3.32$\times$ end-to-end speedup} ($1.52\times$ for Core without reuse, prefetch, or caching; $5.64\times$ at $1.01$\,s/query on follow-up turns; $1.95\times$ pure-GPU speedup; and $4.04\times$ on Video-MME), cuts peak reserved memory by 18.2\% ($24.58$ vs.\ $30.05$\,GiB), and stays within $-1.36$\,pp of the 32-frame baseline ($76.85\%$ vs.\ $78.21\%$; exact McNemar and video-cluster sign-flip both $p{=}0.063$; Section~\ref{sec:experiments}).

    \item Systematic comparisons against three training-free baselines (FastV, FOCUS, OmniZip), component ablations, and zero-shot gate transfer to 9B MiniCPM-o~4.5~\cite{minicpmo45} (\textbf{2.16$\times$ overall} and $2.70\times$ Video-MME speedup at $77.00\%$ vs.\ $77.76\%$ accuracy, $p{=}0.295$), covering both high-token dynamic-resolution and resampler-compressed omnimodal stacks.
\end{itemize}

The rest of this paper is organized as follows. Section~\ref{sec:related} reviews related work on multimodal LLMs and inference acceleration. Section~\ref{sec:motivation} presents the three empirical observations motivating FasterOmni's design. Section~\ref{sec:method} details codec-aware frame selection, dual-threshold supply gating, calibrated visual token withdrawal, and system-level execution. Section~\ref{sec:experiments} reports baseline comparisons, ablations, and cross-architecture generalization, and Section~\ref{sec:conclusion} concludes with limitations.

% ===================================================================
% Related Work Section for FasterOmni
% ===================================================================

\section{Related Work}
\label{sec:related}

\paragraph{Local Omnimodal Serving and Multi-Turn Caching.}
Recent multimodal models extend large language models from static images to multi-frame video and synchronized audio streams~\cite{llava-next-video,videollama2,qwen2.5-omni,minicpmo45}. LLaVA-NeXT-Video~\cite{llava-next-video} scales zero-shot video understanding via spatiotemporal pooling, VideoLLaMA~2~\cite{videollama2} couples visual-temporal modeling with audio fusion, Qwen2.5-Omni~\cite{qwen2.5-omni} unifies dynamic-resolution video, audio, and text in a Thinker-Talker architecture, and MiniCPM-o~4.5~\cite{minicpmo45} pairs a resampler-compressed SigLIP2 vision tower with frame-interleaved Whisper audio chunks. Local deployments must run these models with low latency on a single 24--32\,GB workstation GPU, similar to the single-GPU serving setting studied for text LLMs by FlexGen~\cite{flexgen} and PowerInfer~\cite{powerinfer}. In this regime, 32-frame inference on Qwen2.5-Omni-7B generates $\sim$11,520 visual tokens alongside audio, using 22.18\,GiB allocated (30.05\,GiB reserved) memory and spending 59.9\% of wall-clock time on host media preparation (85.3\% on resampler-compressed MiniCPM-o~4.5). Static compression methods such as quantization~\cite{smoothquant}, distillation~\cite{tinybert}, and weight pruning~\cite{llama-pruning} shrink parameter footprint, yet leave input decoding and ViT/Whisper encoding untouched. Multi-turn KV-cache systems such as CachedAttention~\cite{cachedattention} and on-device block reuse in VLMCache~\cite{vlmcache} target growing dialogue prefixes or static UI/camera backgrounds via positional reconstruction. For multi-question QA over dynamic videos, query-agnostic frame selection enables a much smaller reuse boundary: \texttt{EncoderCache} stores post-encoder visual and audio embeddings in $\leq 0.2$\,GiB without positional drift or multi-layer KV storage.

\paragraph{Intra-Encoder and In-LLM Multimodal Token Compression.}
Training-free token compression reduces transformer prefill and KV-cache cost by exploiting spatial, temporal, and depth redundancy~\cite{vllm_accel_survey}. Among vision-only Video-LLMs, FastV~\cite{fastv} prunes low-attention visual tokens after layer~2, DivPrune~\cite{divprune} selects diverse tokens before prefill, and HoliTom~\cite{holitom} pairs outer-LLM temporal merging with inner-LLM pruning. EarlyTom~\cite{earlytom} merges frames inside the vision encoder after showing that ViT encoding dominates time-to-first-token once LLM prefill shrinks, and Visual Tokens Withdrawal (VTW)~\cite{vtw} drops \textit{all} visual tokens after a calibrated layer~$K$ once visual information has aggregated into text states. Among audio-visual OmniLLMs, OmniZip~\cite{omnizip} guides visual token merging with segment-level audio saliency, followed by PRIM~\cite{prim2026}, SEATS~\cite{seats2026}, OmniPack~\cite{omnipack}, streaming co-design OmniTide~\cite{omnitide}, layer-adaptive OmniFit~\cite{omnifit}, modality-decoupled OmniScope~\cite{omniscope}, and concurrent SOC~\cite{soc2026}. OmniScope~\cite{omniscope} and OmniFit~\cite{omnifit} show that acoustic and visual cues often peak at different timestamps (\textit{cross-modal salience mismatch}), so one-way audio-guided pruning can discard silent visual answers, and SOC~\cite{soc2026} shows that heavy cross-modal scoring often erodes wall-clock savings. Even intra-encoder compressors still decode all 32 input frames on the host CPU and re-encode features on every query, which caps in-LLM pruners at $1.05\times$--$1.08\times$ end-to-end speedup in our tests (Section~\ref{sec:experiments}). FasterOmni avoids salience mismatch by retaining full cross-modal sequences until a KL-calibrated deep decoder layer (layer~19 on Qwen, layer~22 on MiniCPM-o~4.5) while removing upstream decoding and repeated encoding costs.

\paragraph{Input-Side Frame Selection and Codec-Aware Acceleration.}
Upstream of the backbone, agentic indexing systems such as AVA~\cite{ava2026} retrieve candidate clips from multi-hour streams, clip-level semantic selectors such as AKS~\cite{aks2025} and FOCUS~\cite{focus2025} score dense candidate frames per prompt to trade off relevance and coverage, and ContextTom~\cite{contexttom} clusters decoded frames before ViT encoding. Per-query neural scoring, however, adds multi-second latency ($0.62\times$ baseline speed for FOCUS) and invalidates cross-query feature caching, while pixel-domain clustering still pays full host decoding cost. In the compressed domain, CoVA~\cite{cova2022} identified video decoding as a major bottleneck in CNN analytics cascades. Recent VLM methods also tap bitstream motion vectors and residuals: CodecSight~\cite{codecsight2024} and concurrent CoTAC~\cite{cotac} use P/B-frame motion vectors for streaming KV or token triage, Sheng et al.~\cite{sheng2026codec} guide post-decoding token merging with codec priors, and ReMoRa~\cite{remora2026} trains neural motion-denoising and state-space modules to clean coarse block-motion noise between sparse I-frames. For \textit{training-free} offline QA over natural web clips, raw motion vectors neither denoise cleanly without retraining nor prune moving-camera scenes: our 500-query audit (Section~\ref{subsec:obs1}) shows that static-patch pruning removes 64.70\% of tokens on synthetic CLEVRER~\cite{clevrer} animations but only 0.28\% across 413 natural-video queries, while still requiring sequential GOP traversal. Most closely related on the frontend, concurrent CodecSelect~\cite{codecselect} scores frames during bitstream decoding using residual energy and intra-block ratios for single-query vision LMMs. FasterOmni differs in three ways: (1)~it selects keyframes \textit{before pixel decoding} from container packet tables and decodes them via seek-first random access, preserving minimax temporal coverage that novelty weighting relaxes (Section~\ref{subsec:frame_selection}); (2)~it introduces a \textit{dual-threshold I-frame supply gate} ($N_{\min}{=}4, N_{\text{floor}}{=}24$) across scarce, moderate, and dense GOP regimes; and (3)~it pairs query-agnostic keyframe selection with \texttt{EncoderCache}, process-isolated \texttt{PrefetchRingBuffer}, and calibrated VTW for end-to-end omnimodal inference.

% ===================================================================
% Motivation Section for FasterOmni
% Three key observations leading to the design
% ===================================================================

\section{Motivation}
\label{sec:motivation}

Running omnimodal video reasoning on single-GPU workstations and local edge servers imposes tight memory, compute, and latency budgets. Static model compression methods such as quantization, pruning, and distillation shrink model weights, yet leave upstream video decoding and repeated frame encoding untouched. Selecting a compact frame subset from thousands of source frames also presents an input-level trade-off: uniform pixel sampling decodes intermediate frames regardless of codec cost, whereas semantic selectors add multi-second per-query overhead from auxiliary scoring models.

FasterOmni's design builds on three empirical observations: (1)~I-frames act as self-contained anchors for random-access sampling; (2)~I-frame counts vary widely across video sources, making fixed-ratio keyframe sampling brittle; and (3)~thousands of visual tokens remain even after frame selection, keeping LLM prefill expensive.

% -------------------------------------------------------------------
\subsection{Observation 1: I-frames as Codec-Derived Structural Anchors}
\label{subsec:obs1}

Video codecs partition a stream into Groups of Pictures (GOPs), each starting with an I-frame. \textbf{I-frames encode complete pixel information and decode independently} via seek-first random access. By contrast, P- and B-frames store motion-compensated residuals relative to earlier or bidirectional references, so reconstructing an arbitrary P/B-frame requires sequentially decoding its preceding reference chain within the GOP~\cite{cova2022}. Under a 16--32 frame memory budget (32 frames already produce 11,520 visual tokens and 30.05\,GiB reserved memory on Qwen2.5-Omni-7B), whether P/B-frames pay off depends on keyframe supply. When a clip contains enough self-contained I-frames, pure I-frame sampling avoids reference-chain decoding and matches uniform pixel sampling ($>90\%$ P/B-frames) on dynamic and temporal reasoning (Section~\ref{sec:experiments}). P/B-frames become necessary mainly when keyframes are scarce, such as short clips with $\le 2$ I-frames.

Since reconstructing full P/B-frame pixels is costly, we next ask whether P/B-frame motion vectors from the bitstream can reduce compute instead. Without retraining, a direct approach is to prune static spatial patches before ViT encoding using raw motion vectors, following CodecSight's~\cite{codecsight2024} streaming heuristic. We tested this strategy on a 500-query diagnostic subset (261 unique videos: all 224 MVBench clips plus 37 Video-MME and NExT-QA videos). Motion vectors were extractable across 96.1\%--99.98\% of P/B-frames (245/261 clips), yet Table~\ref{tab:codecsight_audit} shows a sharp split once MVBench is separated into synthetic static-background CLEVRER~\cite{clevrer} animations and natural videos. On CLEVRER (75 videos, 87 questions), static-patch pruning works as intended in stationary scenes and removes \textbf{64.70\%} of visual tokens across all 75 clips. Across the remaining 149 natural MVBench clips (151 questions), however, question-weighted removal drops to \textbf{0.58\%} (0.11\% anchor-safe): \texttt{perception} reaches 0.08\%, \texttt{Moments\_in\_Time} 0.45\%, \texttt{FunQA} 0.52\%, \texttt{ssv2}/\texttt{vlnqa} 0.00\%, and \texttt{scene\_qa} 0.00\% under anchor protection. Combined with Video-MME (0.07\%) and NExT-QA (0.06\%), all 413 natural-video queries yield just \textbf{0.28\%} token removal (5.85\% including CLEVRER). Real-world clips carry continuous camera and subject motion, and exporting motion vectors (\texttt{export\_mvs}) still requires sequential GOP traversal and reference-chain decoding. Feeding coarse block-level motion vectors directly as motion features, meanwhile, requires training dedicated neural denoisers as in ReMoRa~\cite{remora2026} and cannot be applied to frozen off-the-shelf backbones. Weighting I-frames by packet-level codec heuristics also gave no accuracy gain over uniform keyframe placement (Section~\ref{subsec:frame_selection}; Appendix~\ref{app:weighted_vs_uniform}). Pre-decoding uniform I-frame selection with seek-first random access is therefore a better fit for training-free offline QA.

\begin{table}[t]
    \centering
    \footnotesize
    \setlength{\tabcolsep}{4pt}
    \caption{CodecSight-style P/B-frame static-patch pruning audit on the 500-query (261-video) diagnostic subset. Separating MVBench by source shows that pruning comes almost entirely from synthetic fixed-camera CLEVRER animations (64.70\%), whereas all 413 natural-video queries remove only 0.28\% of visual tokens.}
    \label{tab:codecsight_audit}
    \begin{tabular}{@{}lrrrr@{}}
        \toprule
        Cohort & Vid.\ / Qs & Tok.\ Rem. & Q-Tok.\ Rem. & Safe Rem. \\
        \midrule
        Video-MME & 8 / 24 & 0.07\% & 0.07\% & 0.00\% \\
        NExT-QA & 29 / 238 & 0.06\% & 0.06\% & 0.00\% \\
        MVBench (natural) & 149 / 151 & 0.59\% & 0.58\% & 0.11\% \\
        MVBench (CLEVRER, synth.) & 75 / 87 & 64.58\% & 64.70\% & 64.70\% \\
        \midrule
        All natural (excl.\ CLEVRER) & 186 / 413 & 0.50\% & \textbf{0.28\%} & 0.05\% \\
        Combined (all cohorts) & 261 / 500 & 9.45\% & 5.85\% & 5.64\% \\
        \bottomrule
    \end{tabular}
\end{table}

\textbf{Key insight:} Because I-frames decode independently, they act as natural \textbf{structural anchors} for random-access temporal sampling, whereas fixed codec-score heuristics gave no accuracy gain in our tests. We therefore use uniform I-frame selection by default to preserve temporal coverage (Section~\ref{subsec:frame_selection}).

% -------------------------------------------------------------------
\subsection{Observation 2: Unstable I-frame Supply}
\label{subsec:obs2}

\begin{figure}[t]
    \centering
    \includegraphics[width=0.98\linewidth]{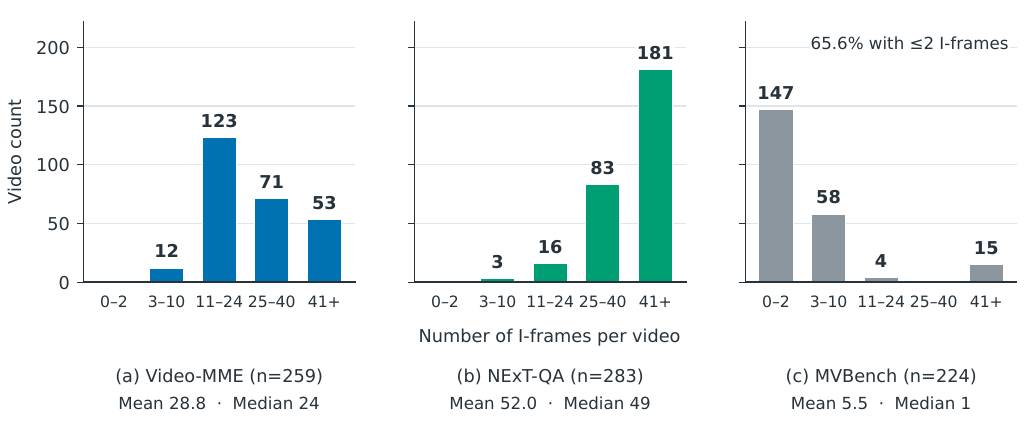}
    \caption{I-frame supply across all 766 unique videos (demux keyframe packets per clip). Keyframe counts span scarce clips in MVBench, moderately spaced web encodings in Video-MME, and densely transcoded clips in NExT-QA.}
    \label{fig:iframe_distribution}
\end{figure}

Sampling I-frames at a fixed ratio runs into an immediate practical problem: \textbf{I-frame density varies widely across video sources}. Measuring keyframe counts across all three benchmarks reveals a heavily skewed distribution (Figure~\ref{fig:iframe_distribution}).

Figure~\ref{fig:iframe_distribution} shows two failure modes of fixed-ratio keyframe subsampling. First, MVBench clips contain very few keyframes (238 questions, 224 videos; median 1 I-frame). Forcing I-frame-only selection retains an average of just 2.98 frames and drops accuracy to 50.84\%, whereas falling back to pixel-domain sampling ($N_{\min}{=}4, N_{\text{floor}}{=}0$) restores accuracy to 67.23\% (\textbf{+16.39\,pp}; 66.81\% under default $N_{\text{floor}}{=}24$; Figure~\ref{fig:gating_effect}). Second, uniformly transcoded NExT-QA videos ($\sim$1.0\,s GOPs, median 49 raw / 48 valid I-frames) keep 24 I-frames at a 0.5 retention ratio with negligible accuracy change, whereas YouTube-sourced Video-MME clips use longer GOP intervals ($\sim$3.4\,s, median 24 I-frames). Halving those 24 keyframes leaves only 12 frames and hurts fine-grained attribute, counting, and OCR queries, even though additional self-contained I-frames remain available in the file.

Our dual-threshold gate inspects keyframe counts before decoding: it falls back when the initial sample budget is below $N_{\min}{=}4$, and otherwise keeps extra available I-frames up to $N_{\text{floor}}{=}24$. When preparing each query independently without prefetch (our Core ablation), the median gate time is $26.2$\,ms across 1,322 queries and $10.4$\,ms on MVBench. The full pipeline hides this check behind GPU inference via asynchronous prefetch ($31.8$ and $11.1$\,ms, respectively, in background workers).

\textbf{Key insight:} Codec-aware sampling cannot assume uniform GOP density. Dual-threshold supply gating avoids both keyframe starvation on short clips and under-sampling on sparsely encoded web videos.

% -------------------------------------------------------------------
\subsection{Observation 3: Visual Token Redundancy Persists}
\label{subsec:obs3}

Cutting decoded frames lowers host and vision-encoder overhead, yet \textbf{visual token counts entering the LLM remain high}. Among the 1,104 of 1,322 test questions that take the I-frame path under $N_{\text{floor}}{=}24$, the mean retained input is 23.8 frames (median 24), producing 5,661 visual tokens on average (median 5,040). On Video-MME, the 514 gated queries average 6,967 visual tokens (6,976 across all 518 Video-MME queries, down from 10,443 in 32-frame Qwen).

Upstream encoding and inner-LLM prefill form coupled bottlenecks: compressing only inside the LLM leaves host decoding and vision encoding dominant~\cite{earlytom}, whereas reducing frames alone still feeds thousands of visual tokens into the LLM (and leaves fallback clips uncompressed). Pruning depth inside the decoder also matters in omnimodal models, where key visual cues and audio events often occur at different moments~\cite{omniscope,omnifit}. Dropping visual tokens too early or via one-way audio guidance can discard silent visual cues before cross-modal fusion finishes, whereas deeper decoder blocks rely mainly on aggregated text and audio states~\cite{fastv,vtw}.

This observation points to a two-stage compression design:
\begin{enumerate}[leftmargin=*,nosep]
    \item \textbf{Input-side:} Cut decoded frame counts before pixel decoding via codec-aware selection.
    \item \textbf{Model-side:} Withdraw visual tokens in deeper LLM layers after cross-modal fusion.
\end{enumerate}

Figure~\ref{fig:token_reduction} traces both stages alongside the runtime pipeline on a measured Video-MME query (question 149-1, 32 GOPs with $M_{\text{valid}}{=}31$ after filtering one 5-frame micro-GOP). Under default gating ($N_{\min}{=}4, N_{\text{floor}}{=}24$), I-frame selection trims the input from 32 frames (11,520 visual tokens) to 24 frames (8,640 tokens, $-25\%$), and VTW withdraws all visual positions after layer~19 of the 28-layer Thinker. Across all 1,104 gated questions ($N_{\text{floor}}{=}24$), frame selection cuts input visual tokens by a median of 25.0\% relative to 32-frame uniform sampling on the same questions before VTW removes the remaining 100\% after layer~19.

\textbf{Key insight:} Input-side frame selection and inner-LLM token withdrawal target different bottlenecks. Combining them cuts both upstream decoding/encoding cost and late-layer decoder compute.

% -------------------------------------------------------------------
\subsection{Design Overview}
\label{subsec:design_overview}

Building on these three observations, FasterOmni combines four runtime mechanisms into an end-to-end pipeline (Figure~\ref{fig:token_reduction}):

\begin{figure}[t]
    \centering
    \includegraphics[width=\linewidth]{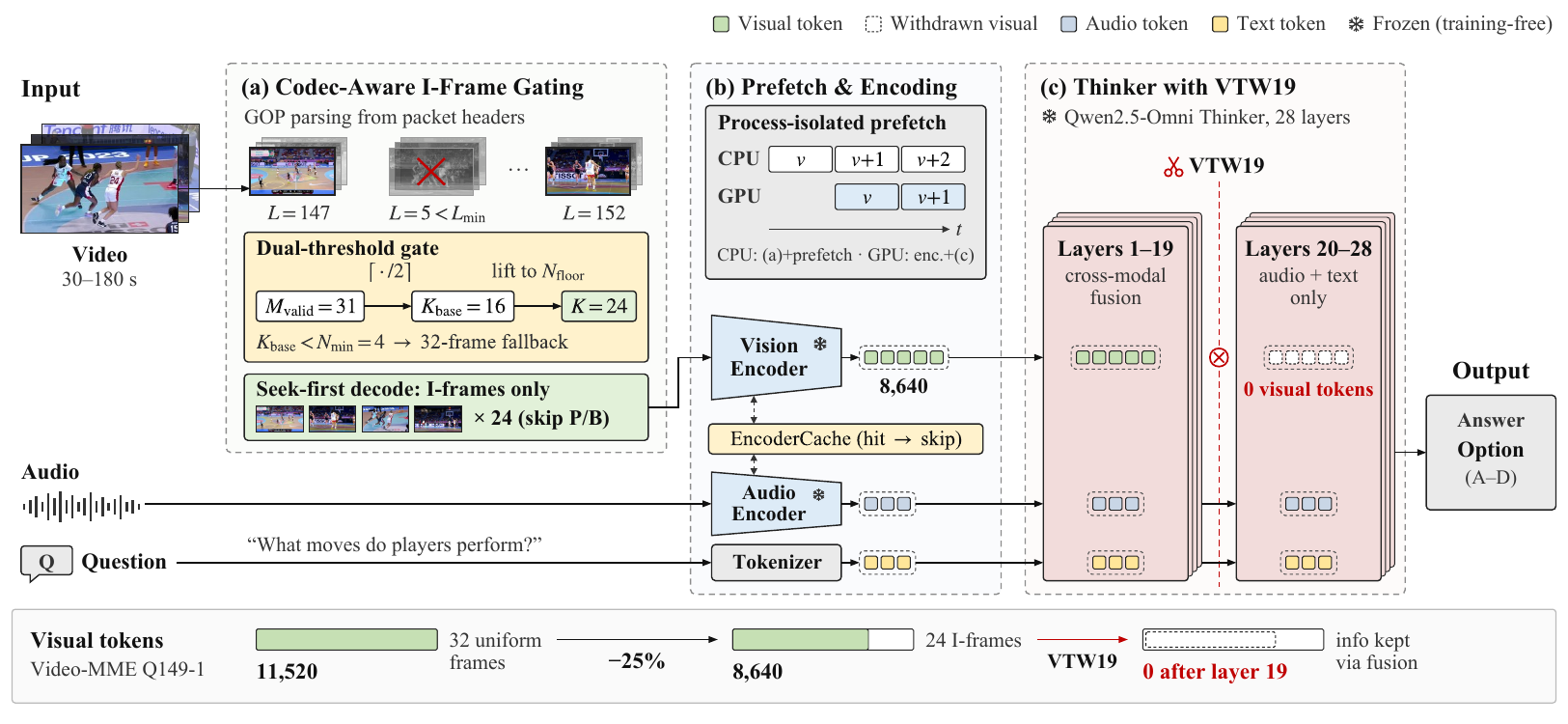}
    \caption{FasterOmni end-to-end architecture illustrated on Video-MME \mbox{Q149-1} ($M_{\text{valid}}{=}31$, $K_{\text{base}}{=}\lceil M_{\text{valid}}/2\rceil{=}16$, lifted to $K{=}N_{\text{floor}}{=}24$). (a)~Codec-aware I-frame gating filters micro-GOPs ($L{<}L_{\min}$) and runs seek-first keyframe decoding ($32 \rightarrow 24$ frames, $11{,}520 \rightarrow 8{,}640$ visual tokens, $-25\%$); (b)~process-isolated CPU prefetch overlaps next-video preparation with GPU encoding, and \texttt{EncoderCache} reuses vision and audio features across repeated queries; (c)~calibrated \texttt{VTW19} withdraws all visual tokens after layer~19 of the 28-layer Thinker while keeping audio and text streams intact.}
    \label{fig:token_reduction}
\end{figure}

\begin{itemize}[leftmargin=*,nosep]
    \item \textbf{Dual-Threshold I-frame Supply Gate}: Before decoding pixels, GOP header parsing filters cut-induced micro-GOPs to count valid keyframes $M_{\text{valid}}$ and base budget $K_{\text{base}} = \min(32, \max(1, \lceil 0.5 M_{\text{valid}} \rceil))$ (Eq.~\eqref{eq:k_base}). If $K_{\text{base}} < N_{\min}$ (default $N_{\min}{=}4$), FasterOmni falls back to 32-frame pixel sampling; otherwise, it retains $K = \min(32, M_{\text{valid}}, \max(N_{\text{floor}}, K_{\text{base}}))$ keyframes (default $N_{\text{floor}}{=}24$) without P/B-frame decoding.

    \item \textbf{Seek-first I-frame Decoding}: Instead of decoding streams sequentially, the decoder seeks directly to selected I-frame timestamps and skips intermediate P/B-frames.

    \item \textbf{Calibrated Visual Token Withdrawal}: After cross-modal fusion in the first 19 Thinker layers, calibrated VTW drops all visual tokens without model retraining, cutting late-layer compute on both gated and fallback clips.

    \item \textbf{EncoderCache and Asynchronous Prefetch}: For repeated queries on the same video (common in multi-turn dialogue and benchmark evaluation), \texttt{EncoderCache} reuses encoded visual and audio features on GPU while background CPU workers decode and prepare upcoming videos in parallel.
\end{itemize}

Section~\ref{sec:method} details the formulation and runtime implementation of each component.

\section{Method}
\label{sec:method}
% ===================================================================
% Method Section: Frame Selection, Gating, Token Withdrawal, and Pipeline
% ===================================================================

\subsection{Codec-Aware Frame Selection}
\label{subsec:frame_selection}

\paragraph{Design Setting.}
Keyframe selection generally trades off \textit{query relevance} and \textit{temporal coverage}~\cite{aks2025}. FasterOmni selects frames \textbf{before pixel decoding} and decouples frame choice from the prompt, keeping decoded frames and encoded features identical across follow-up turns. In our 1,322-query benchmark, this ``select-once, query-many'' design amortizes media preparation and ViT/Whisper encoding across 556 cross-query cache hits (Section~\ref{sec:experiments}) while avoiding the multi-second per-query VLM scoring cost of question-conditioned selectors such as AKS~\cite{aks2025} and FOCUS~\cite{focus2025}.

\paragraph{Temporal Coverage Guarantee.}
Under query-agnostic selection, relevant events can occur at any temporal position. We adopt a worst-case formulation: given $K$ frames to select from a video of duration $T$, what placement minimizes the maximum temporal gap?

\begin{proposition}[Minimax Temporal Gap]
\label{prop:minimax_gap}
For duration $T > 0$ and $K \geq 2$ ordered sampling points $0 = t_1 \leq \cdots \leq t_K = T$ with fixed endpoints, the maximum inter-frame gap $\Delta_{\max} = \max_{i=1}^{K-1} (t_{i+1} - t_i)$ is uniquely minimized by uniform placement $t_i = (i-1)T/(K-1)$, achieving:
\begin{equation}
\Delta_{\max}^{\text{uniform}} = \frac{T}{K-1}
\label{eq:uniform_gap}
\end{equation}
Any non-uniform placement yields $\Delta_{\max} > T/(K-1)$.
\end{proposition}

\noindent Since the $K-1$ intervals sum to $T$, at least one interval has length $\geq T/(K-1)$, with equality if and only if all intervals are equal~\cite{cormen2009}. Uniform placement guarantees that any closed event interval $[a, b] \subseteq [0, T]$ of duration $b - a \geq T/(K-1)$ contains at least one sampled timestamp.

\paragraph{Discrete I-frame Constraint.}
Video codecs restrict random-access sampling to valid keyframe anchors $\{g_1, g_2, \ldots, g_{M_{\text{valid}}}\}$ ($0 \leq g_1 < \cdots < g_{M_{\text{valid}}} < T$, obtained after filtering cut-induced micro-GOPs in Section~\ref{subsec:gating}). We select $K$ keyframes ($2 \leq K \leq M_{\text{valid}}$) via \textit{GOP-index-uniform sampling}, choosing 1-indexed anchor positions $j_i = 1 + \lfloor (i-1)(M_{\text{valid}}-1)/(K-1) \rfloor$ for $i = 1, \ldots, K$ (so $j_1 = 1$ and $j_K = M_{\text{valid}}$). Let $\Delta_{\text{GOP}}^{\max} = \max_{m=1}^{M_{\text{valid}}-1} (g_{m+1} - g_m)$ denote the maximum effective inter-keyframe interval. Because consecutive index steps satisfy $j_{i+1} - j_i \leq \lceil (M_{\text{valid}}-1)/(K-1) \rceil$, the maximum inter-sample temporal gap across general variable-length GOPs satisfies (proof in Appendix~\ref{app:discrete_bound}):
\begin{equation}
\Delta_{\max}^{\text{I-frame}} \leq \left\lceil \frac{M_{\text{valid}} - 1}{K - 1} \right\rceil \Delta_{\text{GOP}}^{\max}.
\label{eq:iframe_gap}
\end{equation}
Under fixed-interval GOP encoding ($g_m = (m-1)\Delta_{\text{GOP}}$ with $\Delta_{\text{GOP}} = T/M_{\text{valid}}$), Eq.~\eqref{eq:iframe_gap} specializes strictly to $\Delta_{\max}^{\text{I-frame}} < \frac{T}{K-1} + \Delta_{\text{GOP}}$, approaching the continuous optimum $T/(K-1)$ when keyframes are dense. Under variable-length web GOPs, increasing $K$ directly shrinks the step multiplier $\lceil (M_{\text{valid}}-1)/(K-1) \rceil$ (Appendix~\ref{app:discrete_bound} bounds full-clip coverage including boundary intervals $[0, g_1]$ and $[g_{M_{\text{valid}}}, T]$).

\paragraph{Alternative: Weighted Selection.}
One might instead rank I-frames by packet-level codec signals such as frame bytes or bitrate, as in concurrent CodecSelect~\cite{codecselect}. Weighting, however, trades worst-case coverage for a visual-novelty heuristic: when high-weight keyframes cluster within an initial $\alpha T$ prefix ($\alpha < 1$), pure top-$K$ selection leaves an uncovered tail of length at least $T(1-\alpha)$, exceeding Eq.~\eqref{eq:uniform_gap} whenever $K > 1 + 1/(1-\alpha)$. Equal-duration bucketed weighting preserves partial coverage but still allows worst-case coverage gaps up to $2T/K$, roughly $2\times$ the uniform bound (Appendix~\ref{app:weighted_bound}). Early exploratory diagnostics also showed limited accuracy headroom within a fixed keyframe pool: exhaustive subset enumeration gained at most $+1/18$ correct answers, and a bucketed four-signal codec heuristic scored $18/24$ versus $20/24$ for uniform selection (Appendices~\ref{app:oracle}--\ref{app:weighted_vs_uniform}). We therefore adopt deterministic \textbf{uniform I-frame sampling} as our default strategy.

\subsection{Dual-Threshold I-frame Supply Gating}
\label{subsec:gating}

Equation~\eqref{eq:iframe_gap} degrades in two ways across real-world video collections. First, short clips with only one or two GOPs (such as 65.6\% of MVBench videos) lack enough keyframes for codec-domain subsampling, leaving gaps above 30\% of the clip duration. Second, web-encoded videos with long GOP intervals (such as YouTube clips in Video-MME, median 24 keyframes at $\sim$3.4\,s spacing) have enough I-frames to enter the codec path, but fixed proportional scaling ($\text{keep\_ratio}=0.5$) halves 24 anchors to 12 frames. That drop inflates $T/(K{-}1)$ and misses fine-grained visual details even though extra self-contained keyframes already sit in the bitstream.

\paragraph{Dual-Threshold Formulation.}
Before decoding pixels, we parse packet headers to obtain GOP frame counts $\{L_1, \ldots, L_M\}$ and filter out cut-induced micro-GOPs shorter than $L_{\min}=10$ frames, leaving $M_{\text{valid}}$ valid I-frame anchors. Given target keep ratio $r=0.5$ and frame cap $K_{\max}=32$, we compute the base proportional count:
\begin{equation}
K_{\text{base}} = \min\!\left(K_{\max},\; \max\!\left(1, \lceil r \cdot M_{\text{valid}} \rceil\right)\right).
\label{eq:k_base}
\end{equation}
FasterOmni controls routing and frame retention with two structural thresholds: a \textit{fallback threshold} $N_{\min} = 4$ (ensuring at least three inter-frame intervals) and a \textit{retention floor} $N_{\text{floor}} = \frac{3}{4} K_{\max} = 24$. Setting $N_{\text{floor}}{=}24$ retains at least $75\%$ of the 32-frame dense budget, bounds nominal uniform spacing to at most $7.83$\,s ($180/23$\,s) on $180$\,s clips, matches the natural 24-frame count of $1$\,s-GOP clips at $r{=}0.5$, and still guarantees $\geq 25\%$ frame reduction relative to $K_{\max}{=}32$ across $7 \leq M_{\text{valid}} \leq 48$. These thresholds define two routes:
\begin{enumerate}[leftmargin=*,nosep]
    \item \textbf{Pixel-domain fallback ($K_{\text{base}} < N_{\min}$):} When valid keyframes are too scarce ($M_{\text{valid}} \leq 6$ at $r{=}0.5, N_{\min}{=}4$), the gate bypasses codec constraints and samples up to $K_{\max}=32$ frames uniformly across all decoded frame types (I/P/B), forwarding them directly to model-side token pruning (\texttt{token\_only} route).
    \item \textbf{Floor-topped I-frame selection ($K_{\text{base}} \geq N_{\min}$):} When keyframe supply is sufficient, the gate selects GOP-index-uniform I-frames (\texttt{frame\_token} route) with retained count:
    \begin{equation}
    K = \min\!\left(K_{\max},\; M_{\text{valid}},\; \max\!\left(N_{\text{floor}}, K_{\text{base}}\right)\right).
    \label{eq:k_floor}
    \end{equation}
\end{enumerate}
Routing depends only on $K_{\text{base}} \geq N_{\min}$, and capping $K$ at $M_{\text{valid}}$ retains existing I-frames up to $N_{\text{floor}}$ \textit{without decoding intermediate P/B-frames}. On dense videos ($M_{\text{valid}} \geq 48$), $K_{\text{base}} \geq 24$ already satisfies the floor. On moderately sparse web videos ($7 \leq M_{\text{valid}} < 48$, since $\lceil 0.5 \times 7 \rceil = 4 = N_{\min}$), Eq.~\eqref{eq:k_floor} retains $\min(M_{\text{valid}}, 24)$ keyframes. In particular, when $7 \leq M_{\text{valid}} \leq 24$, it keeps \textit{every} valid I-frame ($\lceil (M_{\text{valid}}-1)/(K-1) \rceil = 1$ in Eq.~\eqref{eq:iframe_gap}), preserving fine-grained detail under pure keyframe random access.

\paragraph{Empirical Impact.}
In Section~\ref{sec:experiments}, $N_{\min}{=}4$ prevents keyframe starvation on MVBench ($+16.39$\,pp over forced I-frame selection), and $N_{\text{floor}}{=}24$ recovers $+2.32$\,pp ($+12$ correct answers) on sparsely encoded Video-MME clips at a $4.04\times$ end-to-end speedup.

\subsection{Calibrated Visual Token Withdrawal}
\label{subsec:vtw}

Even after gated I-frame selection, the 1,104 queries taking the \texttt{frame\_token} route retain a mean of 23.8 frames and 5,661 visual tokens (median 5,040) on Qwen2.5-Omni-7B, which still dominate transformer prefill and KV-cache memory. To cut inner-LLM compute without retraining or requiring an audio track, FasterOmni integrates calibrated Visual Tokens Withdrawal (VTW)~\cite{vtw} into the language decoder (illustrated below on Qwen2.5-Omni-7B's 28-block Thinker backbone).

\paragraph{Execution Mechanics.}
During prefill, decoder blocks $0$ through $K_{\text{vtw}}-1$ run standard full causal self-attention over the interleaved multimodal sequence (system, visual, audio, and query text tokens), letting visual information aggregate into text and audio states under native multimodal rotary position embeddings (RoPE). Right before decoder block $K_{\text{vtw}}$, a forward pre-hook slices out all visual positions identified from the prompt's vision token IDs:
\begin{itemize}[leftmargin=*,nosep]
    \item Hidden states, position embeddings, and causal attention masks for blocks $K_{\text{vtw}}, \ldots, 27$ retain only non-visual (text and audio) positions, reducing retained visual tokens to zero in the final $28 - K_{\text{vtw}}$ blocks while preserving full audio representations for omnimodal reasoning.
    \item KV caches in blocks $0, \ldots, K_{\text{vtw}}-1$ remain intact; during autoregressive decoding, blocks $\geq K_{\text{vtw}}$ attend only to the compacted non-visual KV cache, cutting both late-layer attention FLOPs and KV-cache growth.
\end{itemize}
\noindent Keeping full visual, audio, and text sequences through the first $K_{\text{vtw}}$ joint decoder blocks (19 on Qwen) avoids the silent-cue loss caused by one-way cross-modal salience mismatch~\cite{omniscope,omnifit}. Sequence-position slicing also works directly with PyTorch fused SDPA kernels without materializing multi-head attention weight matrices~\cite{omnizip}.

\paragraph{Principled Layer Calibration.}
Instead of tuning $K_{\text{vtw}}$ on test splits, we calibrate withdrawal depth on a disjoint 25-question set (19 videos across all three datasets, zero overlap with evaluation clips) using the KL divergence between next-token distributions with and without withdrawal. Requiring a dataset-macro mean $\text{KL} \leq 0.003$ selects $K_{\text{vtw}} = 19$ of 28 blocks ($\text{KL} = 0.0024$) on Qwen2.5-Omni-7B, dropping all visual tokens across the final 9 blocks at a $11.5$\,ms median hook overhead. Applying the same rule selects $K_{\text{vtw}} = 22$ of 36 blocks ($\text{KL} = 0.0012$) on MiniCPM-o~4.5 (Section~\ref{subsec:generalization}).

\subsection{System-Level Execution Pipeline}
\label{subsec:system}

The complete FasterOmni pipeline (\textbf{FasterOmni-Full}) combines dual-threshold gating, seek-first I-frame decoding, and calibrated VTW with prepared-input reuse, \texttt{EncoderCache}, and asynchronous prefetch; in Section~\ref{sec:experiments}, we also report \textbf{FasterOmni-Core}, a per-query ablation that disables reuse, caching, and prefetch. A pluggable \texttt{ModelBackend} registry decouples model-free GOP gating and background prefetch from checkpoint-specific multimodal processors, encoder hooks, and decoder layers.

\paragraph{Seek-First I-Frame Decoding.}
Standard video loaders decode frames sequentially from packet zero even when keeping only sparse timestamps, spending CPU cycles on discarded P/B-frames. Because every target frame on our \texttt{frame\_token} route is an independently decodable GOP anchor, FasterOmni issues container-level \texttt{seek} calls directly to each selected keyframe's presentation timestamp (PTS) via PyAV. This skips preceding GOP reference-chain decoding and falls back to sequential scan only on container seek misses or non-keyframe targets. Verified for exact frame parity across 400 videos, seek-first access cuts median decoder output frames by 98.29\% and speeds up the decoding stage by $4.55\times$.

\paragraph{Cross-Query EncoderCache.}
Interactive video QA and multi-question benchmarks often ask follow-up queries on the same clip. Because FasterOmni's gating and keyframe selection do not depend on the prompt, every query on a clip shares identical visual frames and aligned audio spans. We wrap \texttt{thinker.get\_video\_features} and \texttt{thinker.get\_audio\_features} with a GPU-resident \texttt{bfloat16} LRU \texttt{EncoderCache} (default \texttt{max\_media\_entries}$=2$), keyed by a media-and-policy digest (file identity, gate route, $N_{\min}$, $N_{\text{floor}}$, and selected PTS list) and checked against input shapes and spatiotemporal grids (\texttt{video\_grid\_thw}, \texttt{audio\_feature\_lengths}). Across the 766 benchmark clips ($d{=}3584$), each cached video--audio entry uses $47.9$\,MiB on average (median $43.3$\,MiB, max $101.1$\,MiB), bounding the two-entry cache at $\leq 202.2$\,MiB ($\sim 0.20$\,GiB). This footprint is an order of magnitude smaller than 28-layer KV caches~\cite{cachedattention,vlmcache}, does not depend on prompt ordering, and skips ViT and Whisper execution on hits with bit-identical outputs.

\paragraph{Process-Isolated Asynchronous Prefetch.}
GOP parsing, seek-first decoding, and audio extraction run on CPU, whereas feature encoding and decoder generation run on GPU. FasterOmni offloads media preparation to spawned CPU-only worker processes (\texttt{CUDA\_VISIBLE\_DEVICES=""}, single-threaded BLAS, $30$\,s worker supervisor) feeding a two-slot \texttt{PrefetchRingBuffer} (\texttt{capacity}$=2$, \texttt{max\_workers}$=2$). While the GPU runs queries on video $v$, background workers prepare video $v{+}1$. Across all 1,322 benchmark queries, $84.1\%$ ($1{,}112/1{,}322$) hit an already-ready buffer slot with sub-millisecond wait and zero worker timeouts. Combining input reuse, prefetch, and \texttt{EncoderCache}, Full cuts exposed host decode and consumer-wait time from $4{,}190.4$\,s ($59.9\%$) in 32-frame Qwen ($2{,}554.8$\,s in Core) to $377.5$\,s ($-91.0\%$). That remaining host time consists of $359.1$\,s in inter-inference gaps (already including $214.8$\,s of in-run wait) plus $18.3$\,s of initial cold-start wait, lifting active GPU \texttt{model.generate} share from $28.8\%$ to $48.8\%$.

% ===================================================================
% Experiments Section for FasterOmni
% ===================================================================

\section{Experiments}
\label{sec:experiments}

\subsection{Experimental Setup}

\paragraph{Datasets.}
We evaluate on three video question-answering benchmarks covering general web video, causal action reasoning, and fine-grained motion perception: Video-MME~\cite{videomme}, NExT-QA~\cite{nextqa}, and MVBench~\cite{mvbench}. To keep video coverage broad and limit multi-question correlation on individual clips, we construct a frozen benchmark of \textbf{1,322 questions across 766 unique videos}: \textbf{518 Video-MME} questions (259 videos), \textbf{566 NExT-QA} questions (283 videos), and \textbf{238 MVBench} questions (224 videos). For Video-MME and NExT-QA, we keep all 30--180\,s videos (observed 30.0--131.0\,s) after excluding every clip used in calibration or early ablations, and sample at most 2 questions per video with a fixed seed (\texttt{20261111}) for a controlled 50\% cross-question reuse rate. We retain the frozen 238-question MVBench cohort (2.8--80.0\,s, including 208 clips under 30\,s) without duration filtering to test keyframe scarcity and fallback on short clips. Across the benchmark, \textbf{1,190 questions} (all 518 Video-MME, all 566 NExT-QA, and 106 MVBench queries) contain audio tracks.

\begin{table}[t]
    \centering
    \caption{End-to-end results on 1,322 questions from 766 videos (518 Video-MME, 566 NExT-QA, 238 MVBench). Core processes each query independently. Full adds input reuse, prefetch, and \texttt{EncoderCache}. Speedups use 32-frame Qwen as the baseline. Memory is peak allocated / reserved GiB. Shading marks the default, bold the best result on the full cohort, and underlining the second-best efficiency.}
    \label{tab:main_results}
    \setlength{\tabcolsep}{3.8pt}
    \resizebox{\linewidth}{!}{%
    \begin{tabular}{lccccccc}
        \toprule
        Method & Video-MME & NExT-QA & MVBench & Overall & Wall (s) & Speedup & Mem.\ (GiB) \\
        \midrule
        Qwen baseline (32f) & \textbf{78.76\%} & 82.33\% & 67.23\% & \textbf{78.21\%} & 6,990.3 & 1.00$\times$ & 22.18 / 30.05 \\
        FastV~\cite{fastv} & 78.57\% & 82.33\% & \textbf{67.65\%} & \textbf{78.21\%} & 6,651.3 & 1.05$\times$ & 20.21 / 30.68 \\
        FOCUS~\cite{focus2025} & 76.83\% & \textbf{83.22\%} & 64.71\% & 77.38\% & 11,273.8 & 0.62$\times$ & 22.18 / 25.76 \\
        OmniZip$^\dagger$~\cite{omnizip} & 77.41\% & 82.51\% & 62.26\%$^\dagger$ & 78.49\%$^\dagger$ & 6,309.7$^\dagger$ & 1.08$\times^\dagger$ & 19.53 / 29.85 \\
        \midrule
        FasterOmni-Core ($N_{\text{floor}}{=}24$) & 75.68\% & 82.16\% & 66.81\% & 76.85\% & 4,596.8 & 1.52$\times$ & \textbf{19.51} / 27.29 \\
        \rowcolor{rowhi} \textbf{FasterOmni-Full ($N_{\text{floor}}{=}24$)} & 75.68\% & 82.16\% & 66.81\% & 76.85\% & \underline{2,108.4} & \underline{3.32$\times$} & 19.71 / \textbf{24.58} \\
        FasterOmni-Full ($N_{\text{floor}}{=}0$) & 73.36\% & 82.33\% & 67.23\% & 76.10\% & \textbf{1,864.5} & \textbf{3.75$\times$} & 19.71 / \textbf{24.58} \\
        \bottomrule
    \end{tabular}%
    }
    \vspace{3pt}
    \parbox{\linewidth}{\footnotesize $^\dagger$OmniZip covers 1,190 audio-bearing queries (106/238 MVBench). Wall reports total run time. Paired speedups use summed per-query times (Qwen $6{,}781.2$\,s, OmniZip $6{,}306.3$\,s). On this subset, Core and Full reach $1.54\times$ and $3.61\times$ at $77.73\%$ accuracy. FOCUS memory excludes its separate BLIP process.}
\end{table}

\paragraph{Baselines.}
We compare against the unoptimized 32-frame \textbf{Qwen baseline} and three training-free acceleration methods on the same \texttt{Qwen2.5-Omni-7B}~\cite{qwen2.5-omni} backbone: \textbf{FastV}~\cite{fastv} (pruning 50\% of visual tokens after layer~2), \textbf{FOCUS}~\cite{focus2025} (per-question semantic frame selection capped at 32 frames using a separate BLIP-large~\cite{blip} ITM scorer), and \textbf{OmniZip}~\cite{omnizip} (audio-guided spatiotemporal token compression, adapted to pair audio segments by real frame timestamps and evaluated on all 1,190 audio-applicable questions).

\paragraph{Implementation Details.}
FasterOmni uses a keep ratio $r{=}0.5$, $K_{\max}{=}32$, $L_{\min}{=}10$, $N_{\min}{=}4$, and a default $N_{\text{floor}}{=}24$. \textbf{FasterOmni-Full} runs the complete pipeline: it reuses prepared frames and audio across queries, prefetches the next video with \texttt{PrefetchRingBuffer}, and caches visual and audio features in \texttt{EncoderCache}. To isolate single-query algorithmic gains without cross-query or background runtime optimizations, we also evaluate \textbf{FasterOmni-Core}, an ablation variant that disables input reuse, prefetch, and encoder caching and runs gating, seek-first decoding, and VTW19 independently on each query. All runs use one NVIDIA RTX 5090 (32\,GB), \texttt{bfloat16}, and SDPA. A 30-question Video-MME calibration verified timing stability within 0.26\% across sessions ($228.80$ vs.\ $228.21$\,s). We measure wall time from gating through generation with the model resident in memory.

\subsection{Main Results}

\begin{figure}[t]
    \centering
    \includegraphics[width=\linewidth]{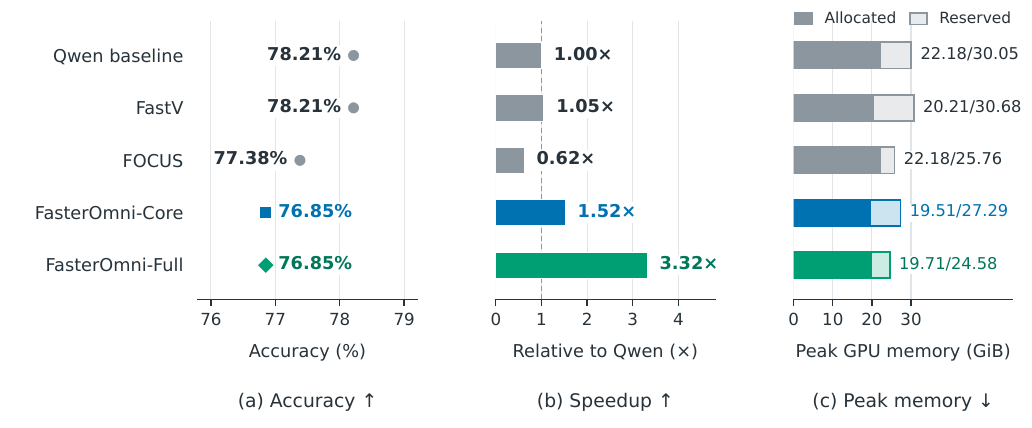}
    \caption{Results on 1,322 questions ($N_{\min}{=}4, N_{\text{floor}}{=}24$). Core achieves $1.52\times$ speedup. Full adds input reuse, prefetch, and encoder caching to reach $3.32\times$. Both trail 32-frame Qwen by $1.36$\,pp (McNemar $p{=}0.063$). Panel~(c) shows peak allocated (solid) and reserved (light) memory. Table~\ref{tab:main_results} reports OmniZip on the audio subset.}
    \label{fig:baseline_comparison}
\end{figure}

Table~\ref{tab:main_results} and Figure~\ref{fig:baseline_comparison} compare all methods. At $N_{\text{floor}}{=}24$, \textbf{FasterOmni-Core} cuts total wall time from $6{,}990.3$ to $4{,}596.8$\,s (\textbf{1.52$\times$}), and \textbf{FasterOmni-Full} cuts it to $2{,}108.4$\,s (\textbf{3.32$\times$}); on Video-MME, the corresponding speedups reach $1.67\times$ and \textbf{4.04$\times$}. Both variants reach \textbf{76.85\% overall accuracy} (1,016/1,322, $-1.36$\,pp vs.\ Qwen's $78.21\%$). We test accuracy differences under both question-level pairing and 2-question-per-video clustering across all 766 videos (only 1 of 766 videos had both questions shift in the same direction). Overall gaps stay above the $0.05$ significance threshold against 32-frame Qwen (two-sided exact McNemar $p{=}0.063$, exact video-cluster sign-flip $p{=}0.063$), FastV ($78.21\%$, $p{=}0.066$, cluster $p{=}0.069$), and FOCUS ($77.38\%$, $p{=}0.600$, cluster $p{=}0.598$). By dataset, FasterOmni matches Qwen on NExT-QA ($82.16\%$ vs.\ $82.33\%$, $p{=}1.000$) and MVBench ($66.81\%$ vs.\ $67.23\%$, $p{=}1.000$). On sparse-GOP Video-MME, it trails 32-frame Qwen by $-3.08$\,pp ($75.68\%$ vs.\ $78.76\%$, McNemar $p{=}0.020$, cluster $p{=}0.017$; $p{=}0.028$ vs.\ FastV) while matching compression baselines FOCUS ($76.83\%$, $p{=}0.480$) and OmniZip ($77.41\%$, $p{=}0.200$). On the 1,190-question audio-bearing subset, Full reaches $77.73\%$ accuracy (925/1,190 vs.\ OmniZip's $78.49\%$, 934/1,190; McNemar $p{=}0.380$, cluster $p{=}0.380$). Over summed per-query times on that subset, Full delivers \textbf{3.61$\times$} speedup ($1{,}876.1$\,s vs.\ Qwen's $6{,}781.2$\,s; \textbf{1.54$\times$} at $4{,}398.4$\,s for Core), compared with OmniZip's \textbf{1.08$\times$} ($6{,}306.3$\,s; $3.71\times$ vs.\ $1.07\times$ arm wall time across the 1,084 Video-MME and NExT-QA queries).

\paragraph{Why Existing Baselines Underperform End-to-End.}
In Qwen2.5-Omni, GPU \texttt{model.generate} runs vision and audio encoding (unless cached) together with Thinker prefill and decoding. In-LLM pruners (FastV and OmniZip) still decode all 32 frames on CPU and run full ViT and Whisper encoding inside \texttt{model.generate} on every query. That leaves $75.4\%$--$76.9\%$ of wall-clock time outside \texttt{model.generate} ($63.4\%$--$64.8\%$ in host demuxing, decoding, audio extraction, and processor preparation) and caps end-to-end speedup at $1.05\times$--$1.08\times$, with median pruning overheads of $43.4$\,ms and $28.9$\,ms versus FasterOmni's $11.5$\,ms. FOCUS adds a $2{,}884.5$\,ms median selection cost per question ($5{,}638$\,s total across candidate decoding and BLIP scoring), slowing end-to-end execution to $0.62\times$. Running each query independently, Core reaches \textbf{1.52$\times$ speedup} ($1.67\times$ on Video-MME) through seek-first I-frame selection and VTW19. Across all 1,322 queries, GPU \texttt{model.generate} time drops from $2{,}012.5$\,s for Qwen to $1{,}355.8$\,s for Core ($1.48\times$) and $1{,}029.4$\,s for Full (\textbf{1.95$\times$}). Core cuts peak allocated memory by 12.0\% ($19.51$ vs.\ $22.18$\,GiB), and Full cuts peak reserved memory by 18.2\% ($24.58$ vs.\ $30.05$\,GiB).

\paragraph{Dynamic Action Reasoning Without P/B-Frames.}
Because 32-frame Qwen samples frame indices uniformly without codec constraints, over 90\% of its sampled frames in 30\,fps videos are decoded P/B-frames. Within the moderate-to-dense GOP regime ($\sim$1--3\,s keyframe spacing passed by $N_{\min}{=}4$), however, pure I-frame FasterOmni on \texttt{Qwen2.5-Omni-7B} matches the 32-frame baseline on temporal and causal reasoning in NExT-QA ($82.16\%$ vs.\ $82.33\%$, exact McNemar $p{=}1.000$) and across \textit{all four} dynamic and temporal Video-MME subcategories combined: \textbf{99/123 (80.5\%) vs.\ Qwen's 100/123 (81.3\%)}, covering Action Recognition ($47/60$ vs.\ $47/60$), Action Reasoning ($33/39$ vs.\ $32/39$), Temporal Perception ($10/13$ vs.\ $11/13$), and Temporal Reasoning ($9/11$ vs.\ $10/11$). By contrast, 15 of the 16 net Video-MME losses on Qwen fall in static fine-detail subcategories (Attribute Perception $-4$, Counting $-4$, Object Recognition $-4$, and OCR $-3$). Ultra-sparse clips ($K_{\text{base}} < 4$, such as $214/238$ MVBench queries) still require pixel-domain P/B fallback, but self-contained I-frames alone suffice for motion and temporal reasoning on Qwen2.5-Omni-7B once keyframe supply clears the gate.

\paragraph{Exact Parity and Pipeline Utilization.}
Full reuses inputs and cached encoder features on the 556 follow-up queries ($1{,}322-766$) and prefetches upcoming videos. Relative to Core, total GPU \texttt{model.generate} time falls by $326.3$\,s ($1{,}355.8$ to $1{,}029.4$\,s), and end-to-end speedup over Qwen rises from $1.52\times$ to $3.32\times$. Exposed host decoding and waiting account for 59.9\% of wall time in Qwen, 55.6\% in Core, and 17.9\% in Full (17.0\% between inferences and 0.9\% initial wait). GPU \texttt{model.generate} accounts for 28.8\%, 29.5\%, and 48.8\%, respectively. Core and Full produce \textbf{identical frame hashes, prompt token IDs, and outputs} on all 1,322 questions.

\subsection{Ablation Studies}

\begin{figure}[t]
    \centering
    \begin{subfigure}[b]{0.42\linewidth}
        \centering
        \includegraphics[width=\linewidth]{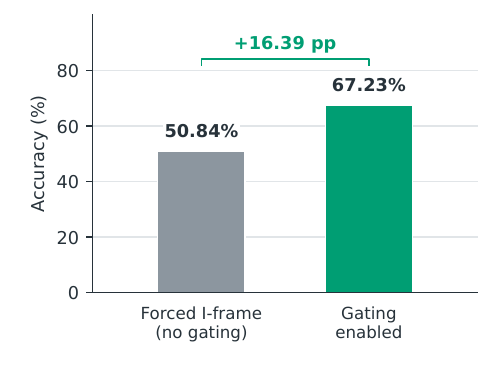}
        \caption{MVBench accuracy.}
        \label{fig:gating_effect_accuracy}
    \end{subfigure}
    \hspace{1.2em}
    \begin{subfigure}[b]{0.42\linewidth}
        \centering
        \includegraphics[width=\linewidth]{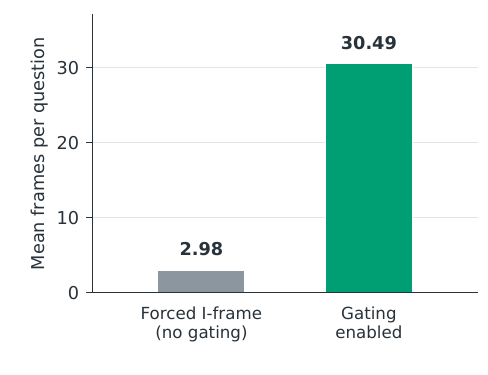}
        \caption{Mean frames per question.}
        \label{fig:gating_effect_frames}
    \end{subfigure}
    \caption{Single-factor ablation of fallback gating ($N_{\min}{=}4, N_{\text{floor}}{=}0$) on MVBench (238 questions, 224 videos): fallback recovers $+16.39$\,pp accuracy ($50.84\% \rightarrow 67.23\%$) by restoring mean input frames ($2.98 \rightarrow 30.49$).}
    \label{fig:gating_effect}
\end{figure}

\paragraph{Fallback Threshold ($N_{\min}$) on MVBench.}
Figure~\ref{fig:gating_effect} isolates the fallback threshold $N_{\min}{=}4$ ($N_{\text{floor}}{=}0$) on MVBench (238 questions, 224 videos). Forcing I-frame-only selection without fallback retains just 2.98 frames on average (Figure~\ref{fig:gating_effect_frames}) and drops accuracy to 50.84\% (Figure~\ref{fig:gating_effect_accuracy}). Enabling $N_{\min}{=}4$ routes 214 of 238 keyframe-scarce queries to pixel-domain fallback (\texttt{token\_only}), restoring mean input frames to 30.49 and recovering \textbf{+16.39\,pp accuracy} (67.23\%, 160/238; adding default $N_{\text{floor}}{=}24$ tops up 9 of the 24 \texttt{frame\_token} queries to 30.67 mean frames and 66.81\% accuracy, 159/238, exact McNemar $p{=}1.000$ vs.\ baseline).

\begin{figure}[t]
    \centering
    \includegraphics[width=\linewidth]{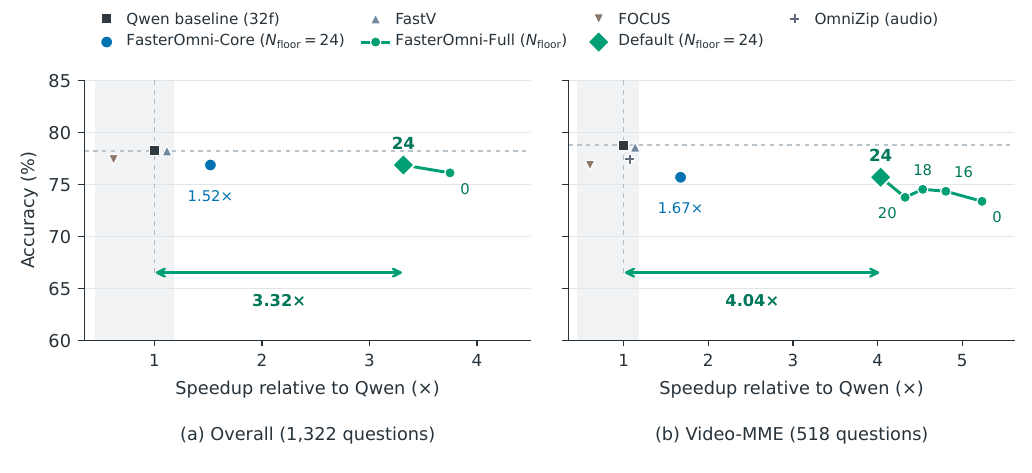}
    \caption{Accuracy versus speedup. (a)~Over all 1,322 queries, we compare Core at $N_{\text{floor}}{=}24$ with Full at 0 and 24. OmniZip covers only the audio subset. (b)~On Video-MME, we vary the floor in Full over $\{0,16,18,20,24\}$. The default of 24 gives $4.04\times$ speedup at $75.68\%$ accuracy.}
    \label{fig:pareto_videomme}
\end{figure}

\paragraph{Sensitivity to Retention Floor ($N_{\text{floor}}$) and Accuracy--Speedup Trade-off.}
To test sensitivity around our structural default $N_{\text{floor}} = \frac{3}{4} K_{\max} = 24$, Figure~\ref{fig:pareto_videomme} plots Full, Core, and the baselines on a shared $60\%$--$85\%$ accuracy scale. Across the full 1,322-question benchmark (panel~a), full-cohort baselines span $0.62\times$--$1.05\times$ ($1.08\times$ for OmniZip on audio queries), Core ($N_{\text{floor}}{=}24$) reaches $1.52\times$, and Full reaches \textbf{3.32$\times$ speedup} ($3.75\times$ at $N_{\text{floor}}{=}0$) within $-1.36$\,pp of Qwen ($76.85\%$ vs.\ $78.21\%$, $p{=}0.063$). On sparse-GOP Video-MME (panel~b, 518 questions), disabling the floor ($N_{\text{floor}}{=}0$) halves YouTube's sparse GOPs to a median of 12 frames ($5.23\times$ speedup, $73.36\%$, 380/518). Raising $N_{\text{floor}} \in \{16, 18, 20, 24\}$ retains more existing keyframes without P/B decoding: $N_{\text{floor}}{=}16$ reaches $74.32\%$ at $4.81\times$, $N_{\text{floor}}{=}18$ reaches $74.52\%$ at $4.53\times$, and $N_{\text{floor}}{=}20$ gives $73.75\%$ at $4.32\times$ due to discrete index-rounding shifts on 24--47-GOP videos. At the default $N_{\text{floor}}{=}24$, Full reaches \textbf{75.68\% accuracy (392/518, +12 correct answers over $N_{\text{floor}}{=}0$, closing 43\% of the gap to 32-frame Qwen)} at \textbf{4.04$\times$ speedup} ($1.67\times$ in Core). Video-MME still trails 32-frame Qwen by $-3.08$\,pp ($78.76\%$, McNemar $p{=}0.020$, cluster $p{=}0.017$), yet $N_{\text{floor}}{=}24$ matches compression baselines FOCUS ($76.83\%$, $p{=}0.480$, $6.7\times$ faster) and OmniZip ($77.41\%$, $p{=}0.200$, $3.8\times$ faster), recovering Attribute Perception ($+6$), Counting ($+2$), Object Reasoning ($+2$), Temporal Perception ($+1$), and OCR ($+1$). Broken down across the five $M_{\text{valid}}$ buckets, $<7$-GOP fallback clips (4 queries) stay at $3/4$, $7\text{--}15$-GOP clips (76 queries) climb from 55 to \textbf{61/76 (matching 32-frame Qwen's 61/76)} ($+6$), $24\text{--}47$-GOP clips (218 queries) gain $+9$ answers ($158 \rightarrow 167$, vs.\ Qwen $173/218$), and $\geq 48$-GOP clips (44 queries) hold at $30/44$ (vs.\ Qwen $32/44$). The remaining $16\text{--}23$-GOP bucket (176 queries) shifts by $-3$ ($134 \rightarrow 131$, vs.\ Qwen $139/176$; net $+6 + 9 - 3 = +12$). Because clips in that band physically contain fewer than 24 keyframes (mean 19.8), they mark the supply ceiling of pure I-frame sampling and point to selective P-frame supplementation as future work.

\paragraph{Inner-LLM Token Pruning Selection.}
We selected our model-side pruning module on a disjoint 96-question development split (72 unique videos excluded from the 1,322-question benchmark, run under $N_{\min}{=}4, N_{\text{floor}}{=}0$ gating with shared pre-decoded frame inputs). Against unpruned inference ($73.96\%$, $1{,}625$\,ms/query, $19.0$\,GiB), we compared four training-free options: greedy diversity pruning (DivPrune~\cite{divprune}, $\sim$10\% slower than unpruned due to pairwise similarity computation), fixed layer-11 70\% retention ($72.92\%$, 70/96, $1{,}541$\,ms, $18.5$\,GiB), vision-only OmniZip keeping $\sim$63\% tokens ($72.92\%$, $1{,}504$\,ms, $18.4$\,GiB), and calibrated \textbf{VTW19} ($72.92\%$, \textbf{1,490\,ms}, \textbf{17.9\,GiB}). VTW19 matched the best pruned accuracy at the lowest latency and memory footprint without requiring an audio track, so we use it as our default model-side module.

\begin{figure}[t]
    \centering
    \includegraphics[width=\linewidth]{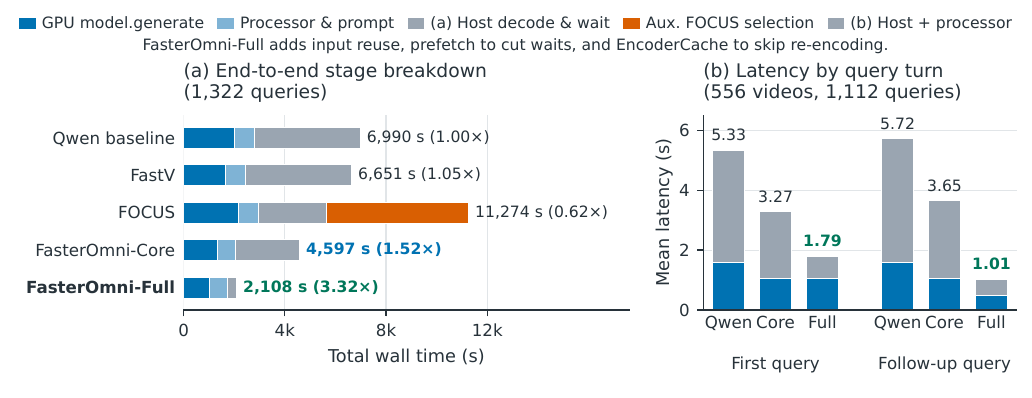}
    \caption{Default gating ($N_{\min}{=}4, N_{\text{floor}}{=}24$). (a)~Total time by stage for 1,322 queries. (b)~Mean latency on 556 videos with two queries each. Core handles each query independently. Full prefetches the next video and reuses inputs on follow-ups. With \texttt{EncoderCache}, GPU time in Full falls $54.8\%$ from first to follow-up query ($1.04$ to $0.47$\,s). Follow-up latency is $1.01$\,s for Full versus $5.72$\,s for Qwen ($5.64\times$).}
    \label{fig:component_contribution}
\end{figure}

\paragraph{End-to-End Stage Breakdown and Multi-Turn Scaling.}
Figure~\ref{fig:component_contribution}(a) breaks down the total time for 1,322 queries. Qwen ($6{,}990.3$\,s) and FastV ($6{,}651.3$\,s) spend $4{,}190.4$--$4{,}215.7$\,s decoding on the host and $787.4$--$798.4$\,s preparing processor inputs. FOCUS spends $5{,}637.6$ of $11{,}273.8$\,s decoding candidates and scoring them with BLIP. With gated sampling and seek-first access, Core reduces host decoding to $2{,}554.8$\,s ($-39.0\%$ vs.\ Qwen). Frame selection and VTW19 reduce GPU \texttt{model.generate} time from $2{,}012.5$ to $1{,}355.8$\,s ($-32.6\%$). In Full, exposed host decoding and waiting fall to $377.5$\,s ($-91.0\%$ vs.\ Qwen), processor preparation takes $701.5$\,s, and GPU time falls to $1{,}029.4$\,s ($1.95\times$ speedup).

Figure~\ref{fig:component_contribution}(b) compares the two queries on each of 556 videos (1,112 queries). Full overlaps prefetch of the next queued video with GPU work on the current video. For the \textbf{first query} on each video, combined host and processor time (gray) falls from $2.23$\,s in Core to $0.75$\,s in Full, while GPU time (blue) is nearly identical ($1.05$ vs.\ $1.04$\,s). Total latency is $5.33$\,s for Qwen, $3.27$\,s for Core, and \textbf{1.79\,s} for Full ($2.98\times$ vs.\ Qwen). For the \textbf{follow-up query}, Full reuses the prepared inputs and \texttt{EncoderCache} bypasses ViT and Whisper. Host and processor work takes $0.54$\,s in total. GPU time drops from $1.04$\,s on Full's first query to $0.47$\,s on its follow-up. Full takes \textbf{1.01\,s}, versus $3.65$\,s for Core and $5.72$\,s for Qwen.

In a separate 96-question development run ($N_{\text{floor}}{=}0$), Core took $255.5$\,s. Reusing prepared inputs reduced this to $218.6$\,s, adding prefetch to $148.0$\,s, and adding \texttt{EncoderCache} to $144.4$\,s ($-43.5\%$ overall). All four configurations answered $69/96$ questions correctly.

\subsection{Cross-Architecture Generalization on MiniCPM-o 4.5}
\label{subsec:generalization}

\paragraph{Zero-Shot Gate Transfer and Layer Calibration.}
To test generalization beyond dynamic-resolution Qwen, we integrate \texttt{MiniCPM-o 4.5}~\cite{minicpmo45} ($\sim$9B parameters) through our \texttt{ModelBackend} interface. Its 36-layer text decoder (\texttt{Qwen3-8B}) belongs to the Qwen family, but its multimodal encoders differ sharply from Qwen2.5-Omni. A 27-layer SigLIP2 vision tower with a learned resampler compresses every video frame into \textit{64 fixed visual tokens} (\texttt{max\_slice\_nums}$=1$, 2,048 visual tokens at 32 frames vs.\ 10,443 mean tokens on Qwen Video-MME), and a 24-layer Whisper-medium encoder processes audio chunks split at inter-frame timestamp midpoints and interleaved after each frame (\texttt{init\_tts=False}, \texttt{bfloat16}, SDPA). We transfer all frontend gating hyperparameters ($N_{\min}{=}4, N_{\text{floor}}{=}24, r{=}0.5, K_{\max}{=}32, L_{\min}{=}10$) \textit{zero-shot}, routing the same 1,104 queries to \texttt{frame\_token} and 218 keyframe-scarce queries to 32-frame fallback (averaging 25.17 frames across all 1,322 queries and 21.10 on Video-MME). Running the same dataset-macro $\text{KL} \leq 0.003$ rule on our disjoint 25-question calibration split (19 videos) selects layer~22 of 36 (\texttt{VTW22}, macro $\text{KL}{=}0.00122$, relative depth $61.1\%$ vs.\ $67.9\%$ on Qwen). Across all 1,322 questions (Table~\ref{tab:minicpm_generalization}), \textbf{FasterOmni-Full} cuts total wall time from $7{,}632.0$ to $3{,}540.3$\,s (\textbf{2.16$\times$ overall}; \textbf{2.70$\times$} on Video-MME [$1{,}419.6$ vs.\ $3{,}830.9$\,s], $1.96\times$ on NExT-QA, $1.47\times$ on MVBench, and $2.31\times$ over summed query times on the 1,190 audio-bearing queries). Full reaches \textbf{77.00\% accuracy} ($1{,}018/1{,}322$ vs.\ $77.76\%$, $-0.76$\,pp; exact McNemar $p{=}0.295$, video-cluster sign-flip $p{=}0.296$, per-dataset cluster $p \geq 0.327$) with \textbf{1,322/1,322 exact input and output token parity} against Core.

\begin{table}[!ht]
    \centering
    \caption{Cross-architecture generalization on \texttt{MiniCPM-o 4.5} (9B) across all 1,322 questions (766 videos) using zero-shot gating ($N_{\min}{=}4, N_{\text{floor}}{=}24$) and 25-question KL-calibrated layer-22 withdrawal (\texttt{VTW22}). \texttt{Uniform Matched-$K$} decodes the exact per-video frame budget $K$ via sequential pixel-domain sampling without VTW; \texttt{Gate + Seek-first} isolates codec-domain keyframe decoding without VTW or cross-query reuse.}
    \label{tab:minicpm_generalization}
    \setlength{\tabcolsep}{3.8pt}
    \resizebox{\linewidth}{!}{%
    \begin{tabular}{lccccccc}
        \toprule
        Configuration & Video-MME & NExT-QA & MVBench & Overall & Wall (s) & Speedup & Mem.\ (GiB) \\
        \midrule
        Uniform-32 baseline & 81.66\% & 81.98\% & 59.24\% & 77.76\% & 7,632.0 & 1.00$\times$ & 19.84 / 24.39 \\
        Uniform Matched-$K$ ($N_{\text{floor}}{=}24$) & \textbf{81.85\%} & \textbf{82.51\%} & \textbf{59.66\%} & \textbf{78.14\%} & 6,093.7 & 1.25$\times$ & 19.84 / 26.08 \\
        Gate + Seek-first ($N_{\text{floor}}{=}24$, no VTW) & 80.31\% & 80.92\% & 59.24\% & 76.78\% & \underline{5,726.6} & \underline{1.33$\times$} & 19.84 / 26.08 \\
        FasterOmni-Core ($N_{\text{floor}}{=}24$, VTW22) & 80.69\% & 80.92\% & \textbf{59.66\%} & 77.00\% & 5,755.0 & \underline{1.33$\times$} & 19.84 / 26.09 \\
        \rowcolor{rowhi} \textbf{FasterOmni-Full ($N_{\text{floor}}{=}24$, VTW22)} & 80.69\% & 80.92\% & \textbf{59.66\%} & 77.00\% & \textbf{3,540.3} & \textbf{2.16$\times$} & 19.84 / \textbf{20.48} \\
        \bottomrule
    \end{tabular}%
    }
\end{table}

\paragraph{Complementary Bottleneck Regime and Trade-offs.}
Comparing the two backbones shows how system bottlenecks shift with visual token density. Because MiniCPM-o~4.5's resampler shrinks visual sequence length by $5.1\times$, static 9B weights ($17.16$\,GiB) dominate peak allocated memory ($\sim 19.84$\,GiB across all five arms, while PyTorch's reserved allocator pool ranges from $20.48$\,GiB in Full to $24.39$--$26.09$\,GiB in uncached runs). GPU \texttt{generate} therefore takes only $14.7\%$ ($1{,}124.4$\,s) of Uniform-32 wall time, shifting $85.3\%$ of latency onto host decoding and frame-interleaved preparation. As a result, \texttt{VTW22} trims pure GPU generation by $7.3\%$ ($934.5 \rightarrow 865.9$\,s) with little net wall-time change in Core ($5{,}755.0$ vs.\ $5{,}726.6$\,s, both $1.33\times$) while recovering $+3$ answers ($77.00\%$ vs.\ $76.78\%$). Relative to sequential pixel decoding at the exact same per-video frame budget (\texttt{Uniform Matched-$K$}, $78.14\%$, $1.25\times$), \texttt{Gate + Seek-first} lifts Video-MME speedup from $1.37\times$ to $1.52\times$ ($2{,}528.5$ vs.\ $2{,}795.3$\,s) with a $-1.36$\,pp overall accuracy gap ($76.78\%$, McNemar $p{=}0.027$; narrowed to $-1.14$\,pp, $p{=}0.072$ in Full). That gap stems from non-uniform keyframe spacing (4 of 5 net Video-MME losses vs.\ Uniform-32 fall in dynamic tasks, $100/123$ vs.\ $104/123$, cluster $p{=}0.344$) and timestamp-coupled audio chunk boundaries (1,008/1,322 queries). At the pipeline level, query-agnostic selection enables \texttt{PrefetchRingBuffer} ($69.5\%$ first-query ready-hit across 766 unique videos and $82.3\%$ across all 1,322 requests, cutting latency on MVBench's 210 single-query videos from $4.31$ to $3.00$\,s, $1.44\times$) and zero-eviction \texttt{EncoderCache} reuse (556/556 video and 544/544 audio follow-up hits). Across the 556 dual-query videos, paired GPU generation drops $65.5\%$ ($0.66$ to $0.23$\,s) and follow-up wall latency improves by $2.95\times$ ($6.10$ to $2.07$\,s). Although query-agnostic pixel-domain policies could share the same prefetch and cache runtime when seek-first access is unnecessary, FasterOmni accelerates both GPU-token-heavy ($3.32\times$) and host-bound ($2.16\times$) omnimodal pipelines under one codec-to-LLM design.

\FloatBarrier
% ===================================================================
% Conclusion and Limitations for FasterOmni
% ===================================================================

\section{Conclusion}
\label{sec:conclusion}

We presented \textbf{FasterOmni}, a training-free, codec-aware acceleration system for interactive and multi-turn omnimodal video reasoning on single-GPU workstations and local edge servers. Instead of treating video decoding and feature encoding as fixed upstream overhead, FasterOmni operates directly on compressed GOP structure before pixel decoding. Our benchmark audit showed that natural offline video QA clips combine skewed keyframe supply with continuous camera motion: raw motion-vector static-patch pruning removes only 0.28\% of visual tokens across natural videos, whereas pure I-frame sampling matches pixel sampling on temporal and causal reasoning whenever keyframe supply is sufficient. Building on these findings, FasterOmni pairs a dual-threshold I-frame supply gate ($N_{\min}{=}4, N_{\text{floor}}{=}24$), minimax-optimal query-agnostic uniform I-frame sampling, and seek-first random-access decoding with cross-query encoder caching, process-isolated asynchronous CPU prefetch, and KL-calibrated visual token withdrawal.

Across 1,322 questions from 766 unique videos in Video-MME, NExT-QA, and MVBench on a single 32\,GB GPU, FasterOmni-Full delivers \textbf{3.32$\times$ end-to-end speedup} on Qwen2.5-Omni-7B ($1.52\times$ for Core on independent queries, $5.64\times$ at $1.01$\,s/query on follow-up turns, $1.95\times$ pure-GPU speedup, and $3.61\times$ vs.\ OmniZip's $1.08\times$ on the 1,190 audio-bearing queries). Full also cuts peak reserved memory by 18.2\% ($24.58$ vs.\ $30.05$\,GiB), raises active GPU generation share from 28.8\% to 48.8\%, and stays within $-1.36$\,pp of 32-frame Qwen ($76.85\%$ vs.\ $78.21\%$, exact McNemar $p{=}0.063$) with exact Core--Full parity. Zero-shot gate transfer with 25-question KL-calibrated \texttt{VTW22} on resampler-based MiniCPM-o~4.5 (9B) yields \textbf{2.16$\times$ overall speedup} ($2.70\times$ on Video-MME, $2.95\times$ on follow-up queries) at $77.00\%$ versus $77.76\%$ accuracy ($p{=}0.295$), and varying $N_{\text{floor}} \in [0, 24]$ on Qwen provides a retraining-free latency--accuracy knob from $3.32\times$ to $3.75\times$ overall ($4.04\times$--$5.23\times$ on Video-MME).

\paragraph{Limitations and Future Work.}
Two limitations point to natural extensions. First, on sparsely encoded web clips with only 16--23 valid keyframes after micro-GOP filtering (median duration 85.7\,s in Video-MME), pure I-frame sampling hits a physical supply ceiling below $N_{\text{floor}}{=}24$. This band accounts for half ($8/16$ net answers) of the $-3.08$\,pp Video-MME gap on Qwen and trails equal-budget pixel sampling on dynamic MiniCPM-o~4.5 clips, making selective, budget-bounded P-frame supplementation within 16--23 GOPs a practical next step. Second, although we evaluate two different omnimodal vision--audio frontends (Qwen2.5-Omni-7B and resampler-compressed MiniCPM-o~4.5), both models use Qwen-family language decoders. Extending FasterOmni to non-Qwen decoder families (such as Llama-based VLMs~\cite{llava-next-video}), online arrival-rate serving traces on 24\,GB GPUs, and upstream retrieval over multi-hour streams~\cite{ava2026} remains future work.

\FloatBarrier
\bibliographystyle{plain}
\bibliography{references}

@article{qwen2.5-omni,
  title   = {{Qwen2.5-Omni} Technical Report},
  author  = {Xu, Jin and Guo, Zhifang and He, Jinzheng and Hu, Hangrui and He, Ting and Bai, Shuai and Chen, Keqin and Wang, Jialin and Fan, Yang and Dang, Kai and Zhang, Bin and Wang, Xiong and Chu, Yunfei and Lin, Junyang},
  journal = {arXiv preprint arXiv:2503.20215},
  year    = {2025}
}

@article{videollama2,
  title   = {{VideoLLaMA} 2: Advancing Spatial-Temporal Modeling and Audio Understanding in {Video-LLMs}},
  author  = {Cheng, Zesen and Leng, Sicong and Zhang, Hang and Xin, Yifei and Li, Xin and Chen, Guanzheng and Zhu, Yongxin and Zhang, Wenqi and Luo, Ziyang and Zhao, Deli and Bing, Lidong},
  journal = {arXiv preprint arXiv:2406.07476},
  year    = {2024}
}

@misc{llava-next-video,
  title        = {{LLaVA-NeXT}: A Strong Zero-Shot Video Understanding Model},
  author       = {Zhang, Yuanhan and Li, Bo and Liu, Haotian and Lee, Yong Jae and Gui, Liangke and Fu, Di and Feng, Jiashi and Liu, Ziwei and Li, Chunyuan},
  month        = {April},
  year         = {2024},
  howpublished = {\url{https://llava-vl.github.io/blog/2024-04-30-llava-next-video/}}
}

@inproceedings{smoothquant,
  title     = {{SmoothQuant}: Accurate and Efficient Post-Training Quantization for Large Language Models},
  author    = {Xiao, Guangxuan and Lin, Ji and Seznec, Mickael and Wu, Hao and Demouth, Julien and Han, Song},
  booktitle = {International Conference on Machine Learning (ICML)},
  year      = {2023}
}

@inproceedings{tinybert,
  title     = {{TinyBERT}: Distilling {BERT} for Natural Language Understanding},
  author    = {Jiao, Xiaoqi and Yin, Yichun and Shang, Lifeng and Jiang, Xin and Chen, Xiao and Li, Linlin and Wang, Fang and Liu, Qun},
  booktitle = {Findings of the Association for Computational Linguistics: EMNLP},
  year      = {2020}
}

@inproceedings{llama-pruning,
  title     = {{LLM-Pruner}: On the Structural Pruning of Large Language Models},
  author    = {Ma, Xinyin and Fang, Gongfan and Wang, Xinchao},
  booktitle = {Advances in Neural Information Processing Systems (NeurIPS)},
  year      = {2023}
}

@inproceedings{vtw,
  title     = {Boosting Multimodal Large Language Models with Visual Tokens Withdrawal for Rapid Inference},
  author    = {Lin, Zhihang and Lin, Mingbao and Lin, Luxi and Ji, Rongrong},
  booktitle = {Proceedings of the AAAI Conference on Artificial Intelligence (AAAI)},
  year      = {2025}
}

@inproceedings{fastv,
  title     = {An Image is Worth 1/2 Tokens After Layer 2: Plug-and-Play Inference Acceleration for Large Vision-Language Models},
  author    = {Chen, Liang and Zhao, Haozhe and Liu, Tianyu and Bai, Shuai and Lin, Junyang and Zhou, Chang and Chang, Baobao},
  booktitle = {European Conference on Computer Vision (ECCV)},
  year      = {2024}
}

@inproceedings{focus2025,
  title     = {{FOCUS}: Efficient Keyframe Selection for Long Video Understanding},
  author    = {Zhu, Zirui and Xu, Hailun and Luo, Yang and Liu, Yong and Sarkar, Kanchan and Yang, Zhenheng and You, Yang},
  booktitle = {International Conference on Learning Representations (ICLR)},
  year      = {2026}
}

@inproceedings{omnizip,
  title     = {{OmniZip}: Audio-Guided Dynamic Token Compression for Fast Omnimodal Large Language Models},
  author    = {Tao, Keda and Shao, Kele and Yu, Bohan and Wang, Weiqiang and Liu, Jian and Wang, Huan},
  booktitle = {IEEE/CVF Conference on Computer Vision and Pattern Recognition (CVPR)},
  year      = {2026}
}

@article{codecsight2024,
  title   = {{CodecSight}: Leveraging Video Codec Signals for Efficient Streaming {VLM} Inference},
  author  = {Zou, Yulin and Chen, Wenyan and Chen, Yan and Rajan, Anya and Park, JooYoung and Nitin, Shivaraman and Luo, Tao and Romero, Francisco and Ustiugov, Dmitrii},
  journal = {arXiv preprint arXiv:2604.06036},
  year    = {2026}
}

@book{cormen2009,
  title     = {Introduction to Algorithms},
  author    = {Cormen, Thomas H. and Leiserson, Charles E. and Rivest, Ronald L. and Stein, Clifford},
  edition   = {3rd},
  publisher = {MIT Press},
  year      = {2009}
}

@inproceedings{videomme,
  title     = {{Video-MME}: The First-Ever Comprehensive Evaluation Benchmark of Multi-modal {LLMs} in Video Analysis},
  author    = {Fu, Chaoyou and Dai, Yuhan and Luo, Yongdong and Li, Lei and Ren, Shuhuai and Zhang, Renrui and Wang, Zihan and Zhou, Chenyu and Shen, Yunhang and Zhang, Mengdan and Chen, Peixian and Li, Yanwei and Lin, Shaohui and Zhao, Sirui and Li, Ke and Xu, Tong and Zheng, Xiawu and Chen, Enhong and Shan, Caifeng and He, Ran and Sun, Xing},
  booktitle = {IEEE/CVF Conference on Computer Vision and Pattern Recognition (CVPR)},
  year      = {2025}
}

@inproceedings{nextqa,
  title     = {{NExT-QA}: Next Phase of Question-Answering to Explaining Temporal Actions},
  author    = {Xiao, Junbin and Shang, Xindi and Yao, Angela and Chua, Tat-Seng},
  booktitle = {IEEE/CVF Conference on Computer Vision and Pattern Recognition (CVPR)},
  year      = {2021}
}

@inproceedings{mvbench,
  title     = {{MVBench}: A Comprehensive Multi-modal Video Understanding Benchmark},
  author    = {Li, Kunchang and Wang, Yali and He, Yinan and Li, Yizhuo and Wang, Yi and Liu, Yi and Wang, Zun and Xu, Jilan and Chen, Guo and Luo, Ping and Wang, Limin and Qiao, Yu},
  booktitle = {IEEE/CVF Conference on Computer Vision and Pattern Recognition (CVPR)},
  year      = {2024}
}

@inproceedings{clevrer,
  title     = {{CLEVRER}: {CoLlision} Events for Video {REpresentation} and Reasoning},
  author    = {Yi, Kexin and Gan, Chuang and Li, Yunzhu and Kohli, Pushmeet and Wu, Jiajun and Torralba, Antonio and Tenenbaum, Joshua B.},
  booktitle = {International Conference on Learning Representations (ICLR)},
  year      = {2020}
}

@inproceedings{blip,
  title     = {{BLIP}: Bootstrapping Language-Image Pre-training for Unified Vision-Language Understanding and Generation},
  author    = {Li, Junnan and Li, Dongxu and Xiong, Caiming and Hoi, Steven},
  booktitle = {International Conference on Machine Learning (ICML)},
  year      = {2022}
}

@inproceedings{divprune,
  title     = {{DivPrune}: Diversity-based Visual Token Pruning for Large Multimodal Models},
  author    = {Alvar, Saeed Ranjbar and Singh, Gursimran and Akbari, Mohammad and Zhang, Yong},
  booktitle = {IEEE/CVF Conference on Computer Vision and Pattern Recognition (CVPR)},
  year      = {2025}
}

@article{vllm_accel_survey,
  title   = {Training-Free Inference Acceleration for Video Large Language Models: Methods, Trade-offs, and Evaluation},
  author  = {Li, Yuqi and Yan, Chuanyue and Rodrigues, Neil and Wang, Xianglong and Feng, Xiaoqin and Liu, Junming and Xiao, Xi and Cheng, Zhongwei and Li, Wei and Chen, Lin and Tian, Yingli},
  journal = {arXiv preprint arXiv:2610.36327},
  year    = {2026}
}

@article{soc2026,
  title   = {Omni-modal Compression can be Surprisingly Simple},
  author  = {Liang, Zhiyuan and Wang, Pengcheng and Zhang, Jianyu and Yang, Jiashu and Zhao, Wangbo and You, Yang},
  journal = {arXiv preprint arXiv:2611.39519},
  year    = {2026}
}

@article{omnipack,
  title   = {{OmniPack}: Unified Token Compression for Efficient Omni-modal Large Language Models},
  author  = {Su, Wanshun and Shi, Yang and Liu, Feihu and Yu, Ziwen and Min, Yan and Zhang, Zhuoran and Wang, Qixun and Wang, Haotian and Liu, Shixuan and Zhang, Yuanxing and Wu, Peng and Huo, Chengfu and Ding, Liang},
  journal = {arXiv preprint arXiv:2608.03812},
  year    = {2026}
}

@article{seats2026,
  title   = {Stage-adaptive Token Selection for Efficient Omni-modal {LLMs}},
  author  = {Xin, Zijie and Yang, Jie and Zhao, Ruixiang and Wang, Tianyi and Rao, Fengyun and Lyu, Jing and Li, Xirong},
  journal = {arXiv preprint arXiv:2605.20035},
  year    = {2026}
}

@article{omnitide,
  title   = {{OmniTide}: Co-Designing Algorithms and Systems for Efficient On-Device {Omni-LLM} Streaming},
  author  = {Shen, Zongshang and Yin, Wangsong and Xu, Daliang and Xu, Mengwei and Liu, Xuanzhe},
  journal = {arXiv preprint arXiv:2609.34653},
  year    = {2026}
}

@article{contexttom,
  title   = {{ContextTom}: Training-Free Video {VLM} Acceleration with Early Spatial Context},
  author  = {Li, Yuqi and Rodrigues, Neil and Wang, Xianglong and Liu, Junming and Xiao, Yi and Feng, Weilun and Yang, Chuangguang and Tian, Yingli and Cheng, Zhongwei and Li, Wei and Chen, Lin},
  journal = {arXiv preprint arXiv:2610.32992},
  year    = {2026}
}

@article{codecselect,
  title   = {Codec-guided Selection Cheaply Removes Redundant Frames for Video {LMMs}},
  author  = {Zanella, Luca and Naeem, Muhammad Ferjad and Xian, Yongqin and Ricci, Elisa and Mancini, Massimiliano and Tombari, Federico and Tonioni, Alessio},
  journal = {arXiv preprint arXiv:2611.36681},
  year    = {2026}
}

@article{cotac,
  title   = {{CoTAC}: Codec-Prior-Guided Token Triage and Compression for Streaming Video Understanding},
  author  = {Zeng, Yinghao and Wang, Qianyu and Bai, Yuanchao and Jiang, Junjun and Liu, Xianming},
  journal = {arXiv preprint arXiv:2612.05248},
  year    = {2026}
}

@article{sheng2026codec,
  title   = {Video Codec-Guided Training-Free Token Compression for Video Large Language Models},
  author  = {Sheng, Xihua and Liu, Ruijie and Chen, Chang Wen},
  journal = {arXiv preprint arXiv:2610.12959},
  year    = {2026}
}

@inproceedings{powerinfer,
  title     = {{PowerInfer}: Fast Large Language Model Serving with a Consumer-grade {GPU}},
  author    = {Song, Yixin and Mi, Zeyu and Xie, Haotong and Chen, Haibo},
  booktitle = {Proceedings of the ACM SIGOPS Symposium on Operating Systems Principles (SOSP)},
  year      = {2024}
}

@inproceedings{flexgen,
  title     = {{FlexGen}: High-Throughput Generative Inference of Large Language Models with a Single {GPU}},
  author    = {Sheng, Ying and Zheng, Lianmin and Yuan, Binhang and Li, Zhuohan and Ryabinin, Max and Chen, Beidi and Liang, Percy and R{\'e}, Christopher and Stoica, Ion and Zhang, Ce},
  booktitle = {International Conference on Machine Learning (ICML)},
  year      = {2023}
}

@inproceedings{ava2026,
  title     = {{AVA}: Towards Agentic Video Analytics with Vision Language Models},
  author    = {Yan, Yuxuan and Jiang, Shiqi and Cao, Ting and Yang, Yifan and Yang, Qianqian and Shu, Yuanchao and Yang, Yuqing and Qiu, Lili},
  booktitle = {USENIX Symposium on Networked Systems Design and Implementation (NSDI)},
  year      = {2026}
}

@inproceedings{cova2022,
  title     = {{CoVA}: Exploiting Compressed-Domain Analysis to Accelerate Video Analytics},
  author    = {Hwang, Jinwoo and Kim, Minsu and Kim, Daeun and Nam, Seungho and Kim, Yoonsung and Kim, Dohee and Sharma, Hardik and Park, Jongse},
  booktitle = {USENIX Annual Technical Conference (ATC)},
  year      = {2022}
}

@inproceedings{cachedattention,
  title     = {Cost-Efficient Large Language Model Serving for Multi-turn Conversations with {CachedAttention}},
  author    = {Gao, Bin and He, Zhuomin and Sharma, Puru and Kang, Qingxuan and Jevdjic, Djordje and Deng, Junbo and Yang, Xingkun and Yu, Zhou and Zuo, Pengfei},
  booktitle = {USENIX Annual Technical Conference (ATC)},
  year      = {2024}
}

@inproceedings{vlmcache,
  title     = {{VLMCache}: Efficient On-Device Vision-Language Model Inference},
  author    = {Zhang, Yinyuan and Xu, Daliang and Chen, Zhiyang and Wang, Chenghua and Zhang, Ying and Xu, Mengwei and Huang, Gang},
  booktitle = {ACM International Conference on Mobile Systems, Applications, and Services (MobiSys)},
  year      = {2026}
}

@inproceedings{earlytom,
  title     = {{EarlyTom}: Early Token Compression Completes Fast Video Understanding},
  author    = {Wang, Hesong and Jin, Xin and Lu, Lu and Li, Chenhaowen and Chen, Jian and Liu, Qiang and Wang, Huan},
  booktitle = {IEEE/CVF Conference on Computer Vision and Pattern Recognition (CVPR)},
  year      = {2026}
}

@inproceedings{holitom,
  title     = {{HoliTom}: Holistic Token Merging for Fast Video Large Language Models},
  author    = {Shao, Kele and Tao, Keda and Qin, Can and You, Haoxuan and Sui, Yang and Wang, Huan},
  booktitle = {Advances in Neural Information Processing Systems (NeurIPS)},
  year      = {2025}
}

@inproceedings{omnifit,
  title     = {{OmniFit}: Bridging Modalities via Layer-Adaptive Token Compression for Omnimodal Large Language Models},
  author    = {Wang, Zining and Yuan, Zhihang and Zhai, Yingjie and Li, Wenshuo and Shu, Han and Gong, Ruihao and Guo, Jinyang and Liu, Xianglong},
  booktitle = {International Conference on Machine Learning (ICML)},
  year      = {2026}
}

@article{omniscope,
  title   = {{OmniScope}: Modality-Decoupled Token Compression for Omnimodal Large Language Models},
  author  = {Su, Jinsen and Luo, Yongdong and Ma, Yuexiao and Hu, Yibo and Jin, Meiguang and Zheng, Xiawu},
  journal = {arXiv preprint arXiv:2607.23193},
  year    = {2026}
}

@inproceedings{prim2026,
  title     = {{PRIM}: Cooperative Dynamic Token Compression for Efficient Large Multimodal Models},
  author    = {Li, Song and Xiong, Yongping},
  booktitle = {International Conference on Machine Learning (ICML)},
  year      = {2026}
}

@inproceedings{aks2025,
  title     = {Adaptive Keyframe Sampling for Long Video Understanding},
  author    = {Tang, Xi and Qiu, Jihao and Xie, Lingxi and Tian, Yunjie and Jiao, Jianbin and Ye, Qixiang},
  booktitle = {IEEE/CVF Conference on Computer Vision and Pattern Recognition (CVPR)},
  year      = {2025}
}

@inproceedings{remora2026,
  title     = {{ReMoRa}: Multimodal Large Language Model based on Refined Motion Representation for Long-Video Understanding},
  author    = {Yashima, Daichi and Kurita, Shuhei and Oda, Yusuke and Sugiura, Komei},
  booktitle = {IEEE/CVF Conference on Computer Vision and Pattern Recognition (CVPR)},
  year      = {2026}
}

@article{minicpmo45,
  title   = {{MiniCPM-o 4.5}: Towards Real-Time Full-Duplex Omni-Modal Interaction},
  author  = {Cui, Junbo and Xu, Bokai and Wang, Chongyi and Yu, Tianyu and Sun, Weiyue and Xu, Yingjing and Wang, Tianran and He, Zhihui and Ma, Wenshuo and Cai, Tianchi and others},
  journal = {arXiv preprint arXiv:2604.27393},
  year    = {2026}
}

\clearpage
\appendix
% ===================================================================
% Appendix: Formal Coverage Proofs and Exploratory Diagnostics
% ===================================================================

\section{Temporal Coverage: Proofs and Experimental Evidence}
\label{app:coverage}

\subsection{Proof of Proposition~\ref{prop:minimax_gap}}
\label{app:proof_minimax}

\textbf{Claim:} For duration $T > 0$ and $K \geq 2$ ordered sampling points $0 = t_1 \leq \cdots \leq t_K = T$ with fixed endpoints, the maximum inter-frame gap $\Delta_{\max} = \max_{i=1}^{K-1} (t_{i+1} - t_i)$ is uniquely minimized when frames are placed uniformly at $t_i = (i-1) \cdot T/(K-1)$ for $i = 1, \ldots, K$, achieving $\Delta_{\max}^{\text{uniform}} = T/(K-1)$.

\textbf{Proof:} Define the intervals $\delta_i = t_{i+1} - t_i$ for $i = 1, \ldots, K-1$. Since $t_1 = 0$ and $t_K = T$, we have:
\begin{equation}
\sum_{i=1}^{K-1} \delta_i = T
\end{equation}

By the pigeonhole principle, if all $\delta_i < T/(K-1)$, then:
\begin{equation}
\sum_{i=1}^{K-1} \delta_i < (K-1) \cdot \frac{T}{K-1} = T
\end{equation}
which contradicts the sum constraint. Therefore, $\max_i \delta_i \geq T/(K-1)$.

Equality is achieved if and only if all intervals are equal: $\delta_i = T/(K-1)$ for all $i$, corresponding to uniform placement $t_i = (i-1) \cdot T/(K-1)$. Any non-uniform placement introduces unequal intervals summing to $T$, forcing at least one $\delta_j > T/(K-1)$ and strictly increasing $\Delta_{\max}$. \qed

\subsection{Discrete I-frame Bound}
\label{app:discrete_bound}

In practice, random-access frames are selected from the $M_{\text{valid}}$ valid keyframe timestamps $0 \leq g_1 < g_2 < \cdots < g_{M_{\text{valid}}} < T$ retained after micro-GOP filtering ($L_{\min}=10$). For $2 \leq K \leq M_{\text{valid}}$, the idealized integer-index rule underlying our implementation (\texttt{np.linspace(0, M\_valid - 1, K).astype(int)} in 0-based indexing) performs GOP-index-uniform sampling:

\textbf{Algorithm (1-indexed):}
\begin{enumerate}[leftmargin=*,nosep]
    \item Compute $K$ keyframe indices: $j_i = 1 + \left\lfloor \frac{(i-1)(M_{\text{valid}}-1)}{K-1} \right\rfloor$ for $i = 1, \ldots, K$ (so $j_1 = 1$ and $j_K = M_{\text{valid}}$).
    \item Return the I-frames at those indices: $\{g_{j_1}, g_{j_2}, \ldots, g_{j_K}\}$
\end{enumerate}

\textbf{General Variable-GOP Bound and Constant-GOP Specialization:} Let the maximum effective inter-keyframe duration be $\Delta_{\text{GOP}}^{\max} = \max_{m=1}^{M_{\text{valid}}-1} (g_{m+1} - g_m)$. Across arbitrary variable-length GOPs, the maximum inter-sample temporal gap $\Delta_{\max}^{\text{I-frame}} = \max_{i=1}^{K-1}(g_{j_{i+1}} - g_{j_i})$ satisfies:
\begin{equation}
\Delta_{\max}^{\text{I-frame}} \leq \left\lceil \frac{M_{\text{valid}} - 1}{K - 1} \right\rceil \Delta_{\text{GOP}}^{\max}.
\end{equation}
Accounting for clip boundary intervals $[0, g_1]$ and $[g_{M_{\text{valid}}}, T]$, full-clip coverage $\Delta_{\mathrm{cov}}^{\text{I-frame}} = \max\{g_1, \Delta_{\max}^{\text{I-frame}}, T - g_{M_{\text{valid}}}\}$ satisfies $\Delta_{\mathrm{cov}}^{\text{I-frame}} \leq \max\{g_1, T - g_{M_{\text{valid}}}, \lceil (M_{\text{valid}} - 1)/(K - 1) \rceil \Delta_{\text{GOP}}^{\max}\}$.
Furthermore, when keyframes are spaced at a constant GOP duration $\Delta_{\text{GOP}} = T / M_{\text{valid}}$ (so $g_m = (m-1)\Delta_{\text{GOP}}$ and the trailing GOP $[g_{M_{\text{valid}}}, T]$ also has length $\Delta_{\text{GOP}}$), every inter-sample gap and the trailing margin strictly satisfy:
\begin{equation}
\Delta_{\max}^{\text{I-frame}} < \frac{T}{K-1} + \Delta_{\text{GOP}}.
\end{equation}

\textbf{Proof:} Set $x_i = (i-1)(M_{\text{valid}}-1)/(K-1)$ and $\delta = x_{i+1} - x_i = (M_{\text{valid}}-1)/(K-1) > 0$. Write $\delta = m + f$ with integer $m = \lfloor \delta \rfloor \geq 0$ and fractional part $f \in [0, 1)$. If $f = 0$, then $\lfloor x_i + \delta \rfloor - \lfloor x_i \rfloor = m = \lceil \delta \rceil$. If $0 < f < 1$, then $x_{i+1} = x_i + m + f < (\lfloor x_i \rfloor + 1) + m + f < \lfloor x_i \rfloor + m + 2$; since $\lfloor x_{i+1} \rfloor$ is an integer, $\lfloor x_{i+1} \rfloor \leq \lfloor x_i \rfloor + m + 1 = \lfloor x_i \rfloor + \lceil \delta \rceil$. Hence $j_{i+1} - j_i = \lfloor x_{i+1} \rfloor - \lfloor x_i \rfloor \leq \lceil (M_{\text{valid}}-1)/(K-1) \rceil$ for every $i = 1, \ldots, K-1$. Summing at most $\lceil (M_{\text{valid}}-1)/(K-1) \rceil$ consecutive intervals of length at most $\Delta_{\text{GOP}}^{\max}$ yields $g_{j_{i+1}} - g_{j_i} \leq \lceil (M_{\text{valid}}-1)/(K-1) \rceil \Delta_{\text{GOP}}^{\max}$ (with clip endpoint margins $g_1 - 0$ and $T - g_{M_{\text{valid}}}$ bounded by the initial and final GOP durations). Under constant spacing $\Delta_{\text{GOP}} = T/M_{\text{valid}}$, using $\lceil \delta \rceil < \delta + 1$ for all real $\delta$ gives $\Delta_{\max}^{\text{I-frame}} \leq \lceil \delta \rceil \Delta_{\text{GOP}} < (\frac{M_{\text{valid}}-1}{K-1} + 1)\Delta_{\text{GOP}} = \frac{T - \Delta_{\text{GOP}}}{K-1} + \Delta_{\text{GOP}} < \frac{T}{K-1} + \Delta_{\text{GOP}}$, while the tail $T - g_{M_{\text{valid}}} = \Delta_{\text{GOP}} < \frac{T}{K-1} + \Delta_{\text{GOP}}$. Note that under variable-length GOPs where short GOPs cluster early and long GOPs occur late, time-nearest mapping and index-uniform sampling differ; setting $N_{\text{floor}} = 24$ forces $K = M_{\text{valid}}$ whenever $7 \leq M_{\text{valid}} \leq 24$, reducing $\lceil (M_{\text{valid}}-1)/(K-1) \rceil$ to $1$. \qed

\subsection{Weighted Selection: Adversarial Gap Analysis}
\label{app:weighted_bound}

When a selector does not pin clip endpoints $0$ and $T$, uncovered intervals at the boundaries must be included alongside internal gaps via the full-clip coverage metric $\Delta_{\mathrm{cov}} = \max\{t_1, \max_{1 \leq i < K}(t_{i+1} - t_i), T - t_K\}$.

\paragraph{Pure Top-K (Unbounded).}
Consider a video where all top-$K$ highest-weight I-frames lie within $[0, \alpha T]$ ($\alpha < 1$). Pure top-$K$ selection leaves at least $[\alpha T, T]$ uncovered, so its full-clip coverage gap satisfies:
\begin{equation}
\Delta_{\mathrm{cov}}^{\text{top-K}} \geq T(1 - \alpha)
\end{equation}
which can approach $T$ (e.g., $\alpha = 0.1 \Rightarrow \Delta_{\mathrm{cov}}^{\text{top-K}} \geq 0.9T$) and strictly exceeds the fixed-endpoint uniform bound $T/(K-1)$ whenever $K > 1 + 1/(1 - \alpha)$.

\paragraph{Bucketed Weighted Selection.}
Partition $[0, T)$ into $K$ equal-duration temporal buckets $[(i-1)T/K, iT/K)$ assuming at least one valid candidate per bucket, and pick the highest-weight I-frame in each bucket. In the worst case, bucket $i$'s chosen keyframe approaches its left boundary $(i-1)T/K$ while bucket $(i{+}1)$'s chosen keyframe approaches its right boundary $(i{+}1)T/K$ (with boundary gaps $t_1 < T/K$ and $T - t_K \leq T/K$), yielding the tight supremum bound:
\begin{equation}
\Delta_{\mathrm{cov}}^{\text{bucketed}} \leq \frac{2T}{K}
\end{equation}
which is $\frac{2(K-1)}{K} \approx 2\times$ the fixed-endpoint uniform bound $T/(K-1)$ for large $K$.

\textbf{Implication:} Bucketed weighting preserves partial coverage but relaxes the worst-case guarantee by a factor of 2. Whether this trade-off is worthwhile depends on whether the weighting heuristic improves answer accuracy. In our 24-question comparison (Appendix~\ref{app:weighted_vs_uniform}), it did not (20/24 uniform vs.\ 18/24 weighted), so we do not adopt the relaxed bound.

\subsection{Oracle Experiments: Limited Headroom for Dynamic Selection}
\label{app:oracle}

To assess the practical ceiling for frame selection within a fixed I-frame candidate pool, we ran two early exploratory oracle diagnostics on 18 questions (6 each from Video-MME, NExT-QA, and MVBench). These runs used an early prototype configuration (layer-6 token pruning with keep ratio 0.70 and one-token generation for subset enumeration) rather than the final system, and all their Video-MME and NExT-QA videos were excluded when constructing the 1,322-question benchmark. We report them strictly as exploratory diagnostics.

\paragraph{Exhaustive Subset Enumeration.}
Each question was paired with up to 8 GOP-index-uniform I-frame candidates. We evaluated every 4-frame subset (up to $\binom{8}{4} = 70$, or fewer when a video had fewer candidates) using one-token generation to test all combinations:
\begin{itemize}[leftmargin=*,nosep]
    \item Uniform selection: 16/18 correct (88.89\%)
    \item Best subset (verified with full 16-token generation): 17/18 correct (94.44\%)
    \item Improvement ceiling: \textbf{+5.6 percentage points} (1 additional correct answer, on NExT-QA)
\end{itemize}

\paragraph{Ground-Truth Answer Oracle.}
For the 4 questions missed by uniform selection across the 24-question comparison set, we attempted rescue by testing single-slot and two-slot GOP replacements, ranking candidates by the ground-truth answer's logit (an optimistic upper bound).
\begin{itemize}[leftmargin=*,nosep]
    \item Video-MME: 1/1 error rescued (all 6 single-slot replacements failed; a two-slot combination succeeded)
    \item NExT-QA: 0/3 errors rescued (despite testing 29 single-slot + 171 two-slot combinations)
    \item MVBench: no uniform errors in this sample, so no rescue was possible
\end{itemize}

\textbf{Interpretation:} Within a fixed I-frame candidate pool at typical GOP density, dynamic subset selection showed limited headroom in this sample ($+1/18$ correct answers). Most errors under uniform selection persisted even with ground-truth logit search, suggesting that they reflect backbone limits or missing keyframe content rather than suboptimal placement within the pool. Together with the adversarial gap bound, these results support uniform I-frame sampling as a simple, coverage-preserving default.

\subsection{Weighted vs.\ Uniform: Head-to-Head Comparison}
\label{app:weighted_vs_uniform}

On a historical exploratory sample of 24 questions (8 per dataset; 22 unique videos), we compared:
\begin{itemize}[leftmargin=*,nosep]
    \item \texttt{uniform}: GOP-index-uniform I-frames
    \item \texttt{weighted}: fixed codec-score weighting. Standardized packet-byte motion, log I-frame size, bitrate, and temporal-novelty proxies are combined with weights $(0.35, 0.30, 0.20, 0.15)$; the selector preserves endpoints when possible, picks the highest-scoring GOP within each temporal bucket, and fills remaining slots by score.
\end{itemize}
Both configurations used Qwen2.5-Omni-7B with a frame keep ratio of 0.30, a 32-frame cap, a minimum valid GOP length of 10 frames, and L6 token pruning (keep ratio 0.70).

\textbf{Results:}
\begin{center}
\begin{tabular}{lcccc}
\toprule
Method & Video-MME & NExT-QA & MVBench & Total \\
\midrule
Uniform & 7/8 (87.5\%) & 5/8 (62.5\%) & 8/8 (100.0\%) & 20/24 (83.3\%) \\
Weighted & 7/8 (87.5\%) & 4/8 (50.0\%) & 7/8 (87.5\%) & 18/24 (75.0\%) \\
\bottomrule
\end{tabular}
\end{center}

At the question level, both methods were correct on 18 questions and incorrect on 4; uniform alone was correct on 2, and weighting alone on 0. Weighting therefore yielded 0 wins, 22 correctness ties, and 2 losses relative to uniform (pooled two-sided exact McNemar $p{=}0.5$). At the dataset level, weighting tied on Video-MME and obtained one fewer correct answer on each of NExT-QA and MVBench.

\textbf{Conclusion:} This small diagnostic provides descriptive evidence for retaining uniform sampling as the default under the tested configuration; it is not statistically significant. The sample overlaps the initial 500-question split on 2 MVBench questions and the 96-question ablation split on 11 questions (with all diagnostic Video-MME and NExT-QA videos excluded from the expanded 1,322-question evaluation), and its configuration differs from the final system, so we report it as historical exploratory evidence.

\end{document}